\documentclass[]{fairmeta}
\usepackage{amsmath}
\usepackage{amssymb}
\usepackage{xspace}

\usepackage{cuted} %< for strip environment

\usepackage{currfile} %< for \currfilebase macro

\usepackage{caption} %< for "\captionof" commands (teaser)
\usepackage{wrapfig}

\newlength{\cvprcolumnwidth}
\usepackage{tabularx}
\usepackage{array}

\usepackage{multirow}
\usepackage{booktabs}
\usepackage{graphicx,subcaption}
\usepackage{float}
\usepackage{xcolor}

\definecolor{sohyuncolor}{RGB}{30, 100, 200}
\definecolor{stefanocolor}{RGB}{180, 60, 120}
\definecolor{someonecolor}{RGB}{20, 140, 90}

\newcommand{\thetitle}{Edge-Expert VLA: Efficient Multi-View Integration for Vision-Language-Action Models}
\title{\thetitle}

\author[1,2,*]{Sohyun An}
\author[1]{Jieyu Lin}
\author[1]{Anxhelo Diko}
\author[1]{Ziyun Li}
\author[1]{Vikas Natesh}
\author[1]{Gianmarco Ottavi}
\author[1]{Ennio Salemi}
\author[2]{Cho-Jui Hsieh}
\author[2]{Yuchen Cui}
\author[1]{Chiao Liu}
\author[1]{Barbara De Salvo}
\author[1]{Stefano Ambrogio}

\affiliation[1]{Meta Reality Labs}
\affiliation[2]{University of California, Los Angeles}

\contribution[*]{This work was conducted during an internship at Meta Reality Labs}

\abstract{\begin{abstract}
Vision-Language-Action (VLA) models benefit from complementary camera views that mitigate occlusions and limited visibility in robotic manipulation. However, conventional multi-view processing increases visual encoding costs and introduces numerous visual tokens into the large Vision-Language Model (VLM), substantially increasing computation during training and inference. We propose \textbf{Edge-Expert VLA (EE-VLA)}, an efficient and scalable framework that preserves the host VLA's original vision--language pathway while assigning lightweight visual experts to additional cameras. Each expert extracts a single compact token that directly conditions action generation, reducing visual encoding and action-side costs while bypassing the large VLM. These decoupled experts can operate in parallel with the host VLA's vision--language processing or be deployed near their respective cameras to further reduce central computational load. Across three manipulation benchmarks using GR00T N1.7 and $\pi_{0.5}$ models, EE-VLA achieves comparable or improved performance over conventional full multi-view processing. On RoboCasa-GR1-Tabletop-Tasks, five-camera EE-VLA achieves 66.3\% success rate with GR00T N1.7, compared with 66.1\% for conventional processing and 51.2\% for the single-camera baseline. With $\pi_{0.5}$, EE-VLA achieves 59.2\% versus 45.2\% for conventional processing. Scaling from one to five cameras increases inference FLOPs by only 25.0\% with EE-VLA, compared with 214.5\% conventionally, while also reducing training costs and inference latency. 
Further analyses reveal how complementary viewpoints improve robustness to camera disruptions and policy learning efficiency, and characterize the contribution of individual views to action prediction. Overall, EE-VLA provides a scalable approach to leveraging multi-view perception in VLA models with substantially reduced computational overhead.
\end{abstract}
}

\date{\today}
\correspondence{Sohyun An at \email{sohyun0423@cs.ucla.edu}, \\ Stefano Ambrogio at \email{stefanoambrogio@meta.com}}

\begin{document}

\maketitle

\newcommand{\trainingTimeSuppBody}[1]{%
  \centering
  \footnotesize
  \setlength{\tabcolsep}{4pt}
  \captionsetup{position=below}
  \begin{minipage}[t]{0.485\textwidth}
  \centering
  \begin{tabular*}{\linewidth}{@{\extracolsep{\fill}}l rrrrr@{}}
  \toprule
  \textbf{Training time} & 1 & 3 & 5 & 1 cam & 1 cam \\
  (GPU-hours) & cam & cams & cams & 2 edge & 4 edge \\
  \midrule
  GR00T N1.7 (16 GB300) & 91 & 146 & 205 & 126 & 159 \\
  $\pi_{0.5}$ (64 H100) & 430 & 806 & 1186 & 550 & 895 \\
  \bottomrule
  \end{tabular*}
  \end{minipage}
  \hfill
  \begin{minipage}[t]{0.485\textwidth}
  \centering
  \begin{tabular*}{\linewidth}{@{\extracolsep{\fill}}l rrrrr@{}}
  \toprule
  \textbf{Training compute} & 1 & 3 & 5 & 1 cam & 1 cam \\
  (EFLOPs) & cam & cams & cams & 2 edge & 4 edge \\
  \midrule
  GR00T N1.7 & 23.0 & 50.6 & 78.3 & 31.8 & 40.6 \\
  $\pi_{0.5}$ & 204.8 & 450.5 & 707.3 & 215.2 & 225.7 \\
  \bottomrule
  \end{tabular*}
  \end{minipage}
  \par\vspace{8pt}
  \begin{minipage}[t]{0.485\textwidth}
  \centering
  \begin{tabular*}{\linewidth}{@{\extracolsep{\fill}}l rrrrr@{}}
  \toprule
  \textbf{Inference time} & 1 & 3 & 5 & 1 cam & 1 cam \\
  (ms, Jetson AGX Thor) & cam & cams & cams & 2 edge & 4 edge \\
  \midrule
  GR00T N1.7 & 89.8 & 110.4 & 132.7 & 92.0 & 96.1 \\
  $\pi_{0.5}$ & 194.0 & 259.3 & 343.6 & 207.2 & 216.3 \\
  \bottomrule
  \end{tabular*}
  \end{minipage}
  \hfill
  \begin{minipage}[t]{0.485\textwidth}
  \centering
  \begin{tabular*}{\linewidth}{@{\extracolsep{\fill}}l rrrrr@{}}
  \toprule
  \textbf{Inference compute} & 1 & 3 & 5 & 1 cam & 1 cam \\
  (TFLOPs) & cam & cams & cams & 2 edge & 4 edge \\
  \midrule
  GR00T N1.7 & 0.76 & 1.58 & 2.39 & 0.86 & 0.95 \\
  $\pi_{0.5}$ & 2.17 & 4.76 & 7.43 & 2.28 & 2.39 \\
  \bottomrule
  \end{tabular*}
  \end{minipage}

#1{\textbf{Training and inference time and compute costs.}
\textbf{Top left:} Training time in GPU-hours, calculated from average training step time (60k steps on 16 B300 GPUs for GR00T N1.7; 70k steps on 64 H100 GPUs for $\pi_{0.5}$).
\textbf{Top right:} Total training computation in EFLOPs, including forward and backward passes over all training steps with batch size 512.
\textbf{Bottom left:} Inference latency on Jetson AGX Thor at batch size 1 and $256\times256$ resolution per camera, with EE-VLA's edge experts running concurrently with the VLM.
\textbf{Bottom right:} Inference computation in TFLOPs.
}

  \label{tab:robocasa-gr1-training-time}
}
\newcommand{\trainingTimeSupp}{%
\begin{table*}[t]
\trainingTimeSuppBody{\caption}
\end{table*}
}
\newcommand{\trainingTimeSuppHere}{%
\par\medskip
{\trainingTimeSuppBody{\captionof{table}}\par}
\medskip
}

\begin{figure*}[!t]
    \centering
    \includegraphics[width=1\linewidth]{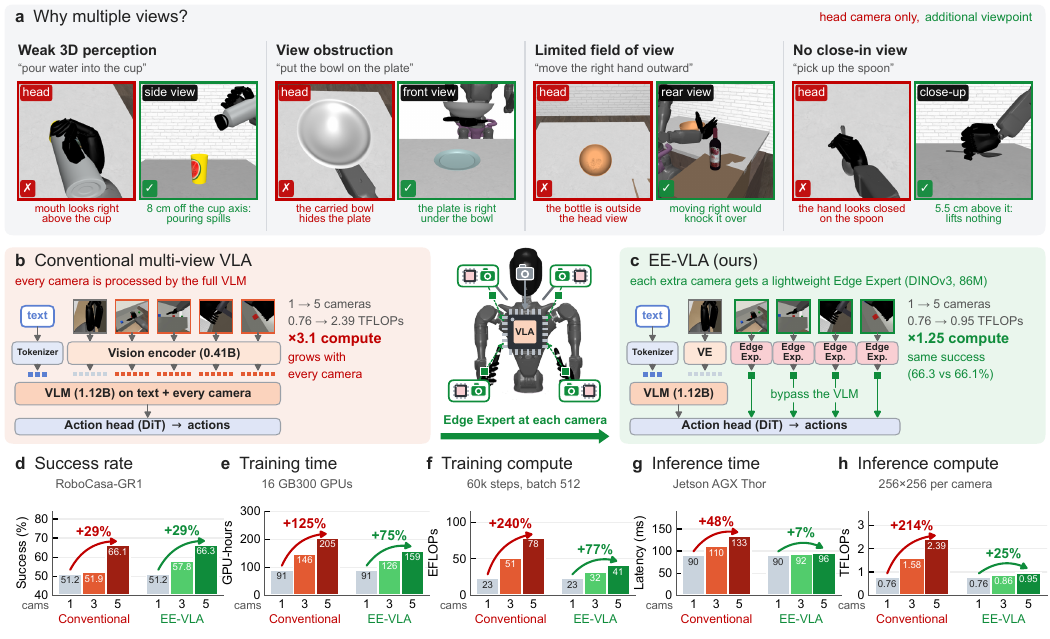}
    \caption{\textbf{Motivation and overview of EE-VLA.} (a) Additional camera views resolve visibility failures of a single head camera. (b) Conventional multi-view VLAs pass every camera through the large VLM ($3.1\times$ inference compute from one to five cameras). (c) EE-VLA encodes extra cameras with lightweight Edge Experts whose compact tokens bypass the VLM ($1.25\times$). (d--h) EE-VLA matches the conventional success rate (66.3\% vs.\ 66.1\%), while from one to five cameras training time grows by 75\% instead of 125\%, training compute by 77\% instead of 240\%, Jetson AGX Thor latency by 7\% instead of 48\%, and inference compute by 25\% instead of 214\%.}
    \label{fig:teaser}
\end{figure*}

\section{Introduction}
\label{sec:introduction}

Vision-Language-Action (VLA) models have emerged as a promising approach to general-purpose robotic manipulation, leveraging large-scale vision-language pretraining to translate visual observations and natural language instructions into robot actions~\cite{brohan2023rt2,kim2025openvla,black2025pi0,black2025pi05,gr00tn1_2025,geminirobotics2025,wu2026lingbotvla2}. However, robotic manipulation often requires visual information from multiple viewpoints, as a single camera provides limited visual coverage and can leave task-relevant objects and interactions occluded or outside its field of view~\cite{jangir2022lookcloser,li2026soma,fan2026peafowl}. By providing complementary observations from different viewpoints, multiple cameras can overcome these visibility limitations while supporting richer spatial understanding of objects and their relationships within the environment~\cite{fan2026peafowl,feng2026seeing,jeong2026learning}. Effectively incorporating these complementary views into VLA models is therefore important for complex robotic manipulation.

Despite these benefits, incorporating multiple camera views into existing VLA models introduces substantial computational overhead during both training and inference. A straightforward approach is to process each additional camera image through the original visual pathway of the pretrained Vision-Language Model (VLM). This increases the visual encoding workload and introduces numerous visual tokens that incur additional computation in both the large VLM and downstream action-generation modules. 
As the number of cameras and their input resolutions grow, the computational demands of conventional multi-view processing increase substantially. For example, increasing the number of cameras from one to five raises inference computation from 0.76 to 2.39 TFLOPs (3.1$\times$) with GR00T N1.7, as illustrated in \Cref{fig:teaser}.
This growing computational burden limits the scalability of multi-view perception, particularly on resource-constrained robotic platforms. The key challenge is therefore to efficiently incorporate additional camera views into VLA models while preserving the benefits of multi-view perception.

To address this challenge, we propose \textbf{Edge-Expert VLA (EE-VLA)}, an efficient and scalable framework for incorporating additional camera views into VLA models. Rather than processing each additional camera input through the large VLM, EE-VLA introduces lightweight edge visual experts that integrate complementary visual information directly into the host VLA's action-generation pathway. As illustrated in \Cref{fig:teaser} (c), each edge expert encodes its observation into a single compact visual token that conditions action prediction while preserving the host VLA's existing vision--language pathway. Depending on the host VLA architecture, these tokens can provide visual conditioning to cross-attention-based action heads~\citep{gr00tn1_2025, shukor2025smolvla, deshpande2026molmob0t} or be prepended to action-token embeddings in Mixture-of-Transformers-based VLAs~\citep{black2025pi0, black2025pi05}. By bypassing the host VLA's original vision--language processing pathway for additional camera views, EE-VLA reduces visual encoding costs and avoids the extra computation introduced by numerous visual tokens in both the large VLM and downstream action-generation modules. Furthermore, the decoupled edge experts can execute concurrently with the host VLA's vision--language processing, with the option to offload additional camera encoding to peripheral compute nodes located near the cameras. In this configuration, only compact visual tokens from the additional views are transmitted to the central VLA, further reducing its computational burden.

We evaluate EE-VLA across three manipulation benchmarks: RoboCasa-GR1-Tabletop-Tasks~\citep{nvidia2025gr00tn1openfoundation}, ColosseumV2~\citep{morgan2026colosseumv2}, and our newly introduced Out-of-Sight Manipulation Benchmark (OoS-Bench), designed to evaluate manipulation scenarios where task-relevant information is occluded or difficult to observe from a single viewpoint. On 24 RoboCasa-GR1-Tabletop-Tasks, five-camera EE-VLA built on GR00T N1.7~\citep{gr00tn1_2025} achieves a 66.3\% average success rate, comparable to full multi-view VLA (66.1\%) and 15.1 percentage points above the single-camera baseline. With $\pi_{0.5}$~\citep{black2025pi05}, five-camera EE-VLA achieves a 59.2\% success rate, compared with 45.2\% for conventional full multi-view processing. To further investigate the benefits of multi-view perception, we analyze robustness to camera disruptions, training-step efficiency, and demonstration data efficiency. We also qualitatively examine camera-wise action sensitivity to characterize how complementary viewpoints influence action prediction.

We further investigate the computational efficiency of EE-VLA during training and inference. 
On RoboCasa-GR1-Tabletop-Tasks, scaling GR00T N1.7 from one to five cameras increases training FLOPs by 240\% with conventional multi-view processing, compared with only 77\% with EE-VLA, while reducing training cost from 205 to 159 GPU-hours.
Scaling from one to five cameras at $256 \times 256$ resolution increases inference FLOPs by only 25.0\% with EE-VLA, versus 214.5\% with conventional multi-view processing. On Jetson AGX Thor, the corresponding latency increases are 7\% and 48\%, respectively. At $640 \times 640$, EE-VLA further limits latency growth to 30\%, compared with 211\% conventionally, achieving a $2.38\times$ speedup.
Offloading the edge experts further reduces central inference latency, achieving a $3.11\times$ speedup over conventional processing. Comparisons with existing VLA acceleration methods further demonstrate a favorable success-rate--latency trade-off. Together, these results show that EE-VLA retains the benefits of multi-view perception while improving computational efficiency during both training and inference.

Our main contributions are summarized as follows:
\begin{itemize}
    \item \textbf{Efficient Multi-View Integration for Pretrained VLAs.}
    We introduce EE-VLA, which incorporates additional camera views through lightweight edge experts and compact action-side conditioning. While preserving the host VLA's existing vision--language pathway, EE-VLA avoids processing additional images through the large VLM and limits the associated token-processing overhead. The decoupled design also supports optional offloading of visual encoding to peripheral compute nodes.

    \item \textbf{Multi-View Manipulation Performance and Computational Efficiency.}
    Across three manipulation benchmarks, including our newly introduced OoS-Bench, EE-VLA achieves comparable or improved performance with lower training and inference computation than conventional multi-view processing. We further evaluate inference scalability across camera counts, resolutions, and embedded platforms, and compare EE-VLA with existing VLA acceleration methods.
    
    \item \textbf{Analysis of Multi-View Perception Benefits.}
    We investigate robustness to camera disruptions and policy learning efficiency in terms of training steps and demonstration data. We further analyze camera-wise action sensitivity qualitatively to examine how individual viewpoints influence action prediction.
\end{itemize}

\begin{figure*}[!t]
    \centering
    \includegraphics[width=1\linewidth]{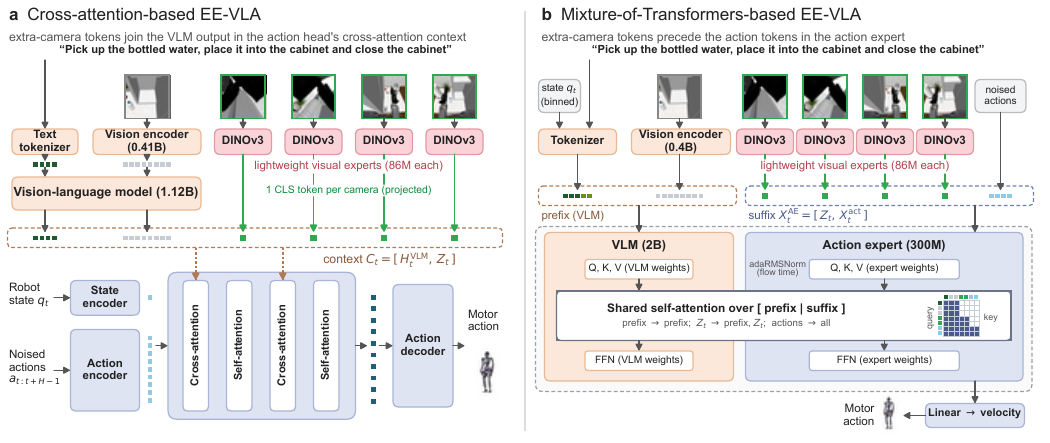}
    \caption{\textbf{Architecture of EE-VLA.} Additional camera views are encoded into compact visual tokens by lightweight visual experts and integrated directly into the action-generation pathway. (a) In cross-attention-based architectures, these tokens augment the conditioning context of the action head. (b) In Mixture-of-Transformers architectures, they are prepended to the action-token sequence to participate in shared attention. Both approaches preserve the original vision--language pathway while bypassing the large VLM for additional views.}
    \label{fig:ee_vla_architecture}
\end{figure*}
\section{Related Work}
\label{sec:related_work}

\noindent\textbf{Multi-View Perception for Robotic Manipulation.}
Robotic manipulation often requires multiple viewpoints, as occlusions and limited visual coverage can make task-relevant objects and interactions difficult to observe from a single camera.
Recognizing this need, \citet{jangir2022lookcloser} combine third-person and wrist-mounted views through cross-view attention, while \citet{li2026soma} leverage spatial memory from multiple observations to handle out-of-view targets.
More recently, \citet{fan2026peafowl} introduce geometry-aware multi-view fusion for bimanual VLA policies, alongside other efforts to improve spatial understanding through complementary viewpoints~\cite{feng2026seeing,jeong2026learning}.
While these studies primarily explore how to effectively leverage complementary visual information for manipulation, EE-VLA focuses on how to incorporate additional viewpoints into pretrained VLAs with minimal computational overhead.

\noindent\textbf{Efficient VLA Inference.}
The computational demands of VLA models have motivated recent efforts to improve inference efficiency through visual token pruning, caching, and model-level optimizations.
\citet{pei2026adp} and \citet{liu2025vlapruner} reduce visual token computation through action-aware pruning, with related pruning strategies also explored for multi-view inference~\cite{li2026bfaplusplus}.
Meanwhile, \citet{xu2025vlacache} exploit temporal redundancy through caching, while \citet{yang2025efficientvla} combine language-layer pruning, visual token selection, and feature caching.
While these methods primarily improve efficiency by optimizing existing VLA inference pathways, EE-VLA pursues the same objective through an alternative approach, reducing the computational overhead of additional views by processing them outside the large VLM.

\section{Edge-Expert VLA}
\label{sec:method}

We introduce Edge-Expert VLA (EE-VLA), a framework for efficiently incorporating additional camera views into VLA models. The central design principle is to decouple the processing of additional visual observations from the host VLA's large vision--language model (VLM). Rather than extending the original VLM pathway with additional camera inputs, EE-VLA employs lightweight visual experts to extract compact representations that directly condition action generation. This design preserves the host VLA's existing vision--language pathway while reducing the computational overhead of multi-view perception.

\subsection{Framework Overview}
\label{sec:framework}

Consider a VLA policy that predicts an action chunk $\hat{\mathbf{a}}_{t:t+H-1}$ from a language instruction $\ell_t$, robot state $\mathbf{q}_t$, and visual observations at time $t$, where $H$ denotes the action prediction horizon. We distinguish between two sets of camera observations: $\mathcal{I}_t^{\mathrm{VLM}} = \{I_{t,1}^{\mathrm{VLM}},\ldots, I_{t,M}^{\mathrm{VLM}}\}, \mathcal{I}_t^{+} = \{I_{t,1}^{+},\ldots,I_{t,K}^{+}\},$
where $\mathcal{I}_t^{\mathrm{VLM}}$ contains the $M$ camera views processed by the host VLA's existing vision--language pathway, and $\mathcal{I}_t^{+}$ contains $K$ additional camera views. This distinction specifies the processing pathway assigned to each observation, rather than its relative importance for manipulation.
A conventional multi-view extension processes both sets of observations through the original VLM pathway. Although this enables access to complementary viewpoints, each additional camera increases visual encoding workload and introduces visual tokens that must be processed by the large VLM and downstream action-generation module.
EE-VLA instead separates the processing of these observations. The existing camera views and language instruction are processed through the host VLA's original vision--language pathway, denoted by $F_{\mathrm{VLM}}$, to produce contextual representations:
\begin{equation}
    H_t^{\mathrm{VLM}}
    =
    F_{\mathrm{VLM}}
    \left(
        \ell_t,\mathcal{I}_t^{\mathrm{VLM}}
    \right).
\end{equation}
Meanwhile, lightweight visual experts encode the additional camera observations into compact visual tokens $Z_t$. The action-generation module then predicts actions conditioned on both representations:
\begin{equation}
    \hat{\mathbf{a}}_{t:t+H-1}
    =
    G_{\mathrm{act}}
    \left(
        H_t^{\mathrm{VLM}},
        Z_t,
        \mathbf{q}_t
    \right),
\end{equation}
where $G_{\mathrm{act}}$ denotes the host VLA's action-generation process.
As illustrated in \Cref{fig:ee_vla_architecture}, EE-VLA introduces additional camera information directly into action generation without increasing the number of camera observations processed by the large VLM. The framework therefore supports multi-view perception through a compact interface between lightweight visual encoding and the existing action-generation architecture.

\subsection{Lightweight Visual Experts}
\label{sec:visual_experts}

EE-VLA assigns a lightweight visual expert to each additional camera view. For the $k$-th camera, an encoder $E_{\psi_k}$ extracts visual features from its observation $I_{t,k}^{+}$. A token selection operator $\mathcal{S}$ produces a compact representation:
\begin{equation}
    h_{t,k}
    =
    \mathcal{S}
    \left(
        E_{\psi_k}(I_{t,k}^{+})
    \right)
    \in \mathbb{R}^{c\times d_e},
\end{equation}
where $c$ denotes the number of retained visual tokens and $d_e$ is the encoder feature dimension.
We instantiate the visual experts using DINOv3 ViT-B/16 (86M parameters)~\citep{simeoni2025dinov3} and retain a single classification (\texttt{[CLS]}) token from each encoder, yielding $c=1$ and $d_e=768$. Consequently, each additional camera contributes only one visual token.
To align these representations with the host VLA's action-generation module, we employ learnable projection modules:
\begin{equation}
    z_{t,k}
    =
    P_{\phi_k}(h_{t,k})
    \in \mathbb{R}^{c\times d_a},
\end{equation}
where $P_{\phi_k}$ maps the expert features into the action-side feature dimension $d_a$. The projected representations from all additional cameras are concatenated:
\begin{equation}
    Z_t
    =
    \operatorname{Concat}_{k=1}^{K}
    z_{t,k}
    \in \mathbb{R}^{Kc\times d_a}.
\end{equation}
Each additional camera has its own visual expert and projection parameters, $\psi_k$ and $\phi_k$. This design enables the experts to process their observations independently and concurrently. More importantly, the compact representations allow additional camera views to condition action prediction without introducing their tokens into the large VLM.

\subsection{Action-Side Multi-View Integration}
\label{sec:action_integration}

EE-VLA integrates the compact visual tokens $Z_t$ directly into the host VLA's action-generation pathway. Since VLA models differ in how their vision--language and action-generation components interact, EE-VLA adapts its integration mechanism to the host architecture. As shown in \Cref{fig:ee_vla_architecture}, we consider two representative designs: (i) cross-attention-based architectures, where a separate action-generation module attends to VLM representations~\citep{gr00tn1_2025, shukor2025smolvla, deshpande2026molmob0t}, and (ii) Mixture-of-Transformers architectures, where the VLM and action expert interact through layer-wise joint attention~\citep{black2025pi0, black2025pi05}.

\noindent\textbf{Cross-Attention-Based Integration.}
As shown in \Cref{fig:ee_vla_architecture} (a), for architectures that employ a separate action head conditioned on VLM representations through cross-attention, EE-VLA augments the conditioning context with additional visual tokens: $C_t = \operatorname{Concat} \left(H_t^{\mathrm{VLM}}, Z_t\right).$
The action head receives the encoded robot state and noisy action embeddings as its inputs, while attending to $C_t$ through its existing cross-attention layers.
In our implementation with a Diffusion Transformer (DiT) action head, the additional camera tokens are incorporated into the cross-attention keys and values alongside the original VLM output. This allows the action head to access complementary visual observations during action generation without requiring the large VLM to process additional camera images. The original vision--language representations and action-generation mechanism are otherwise preserved.

\noindent\textbf{Mixture-of-Transformers-Based Integration.}
As shown in \Cref{fig:ee_vla_architecture} (b), for Mixture-of-Transformers (MoT) architectures, the VLM and action expert maintain separate Transformer parameters while interacting through layer-wise attention. In such architectures, EE-VLA incorporates additional visual tokens into the action-expert sequence rather than the VLM prefix.
Let $X_t^{\mathrm{act}}$ denote the action-token embeddings used by the action expert. We construct its input sequence as $X_t^{\mathrm{AE}} = \operatorname{Concat} \left(Z_t, X_t^{\mathrm{act}}\right).$
The additional visual tokens therefore precede the action tokens within the action-expert sequence. Under the corresponding attention mask, action tokens can attend to both the original VLM prefix and the additional visual tokens, while the VLM prefix remains independent of the action-expert suffix.
Through layer-wise attention, the action expert can incorporate complementary camera information directly into action prediction. Unlike conventional multi-view processing, this mechanism does not extend the image-token sequence processed by the large VLM.

Despite their architectural differences, both integration mechanisms follow the same principle: additional camera observations are represented in a compact way by lightweight visual experts and incorporated on the action-generation side, without expanding the host VLA's original vision--language processing pathway.

\noindent\textbf{Training.}
EE-VLA retains the host VLA's flow-matching objective for action prediction. Given a ground-truth action chunk $\mathbf{a}$, Gaussian noise $\boldsymbol{\epsilon}\sim\mathcal{N}(0,I)$, and flow timestep $\tau\in[0,1]$, we define $\mathbf{a}^{\tau}=(1-\tau)\boldsymbol{\epsilon}+\tau\mathbf{a}$. The resulting EE-VLA policy predicts a velocity field $v_\theta$ by minimizing
\begin{equation}
    \mathcal{L}_{\mathrm{FM}}
    =
    \mathbb{E}_{\tau,\boldsymbol{\epsilon}}
    \left[
    \left\|
    v_{\theta}(\mathbf{a}^{\tau},\tau,\mathbf{c})
    -(\mathbf{a}-\boldsymbol{\epsilon})
    \right\|_2^2
    \right],
\end{equation}
where $\theta$ denotes the trainable model parameters, and $\mathbf{c}$ represents the visual, language, and robot-state conditioning, including the additional camera representations. EE-VLA learns to integrate complementary views under the same flow-matching objective, without additional supervision.

\subsection{Computational Scalability and Deployment}
\label{sec:scalability}

\begin{wraptable}{r}{\cvprcolumnwidth}
\centering
\small
\setlength{\tabcolsep}{3pt}
\renewcommand{\arraystretch}{1.15}
\resizebox{\linewidth}{!}{%
\begin{tabular}{llccc}
\toprule
Arch. & Method & Visual Enc. & VLM & Action Expert \\
\midrule
\multirow{2}{*}{Cross-attn.}
& Conv.
& $\mathcal{O}(KF_H)$
& $\mathcal{O}(\mathcal{V}(B))$
& $\mathcal{O}(Rn_cK T_v\alpha)$ \\
& EE-VLA
& $\mathcal{O}(KF_E)$
& $0$
& $\mathcal{O}(Rn_cK\alpha)$ \\
\midrule
\multirow{2}{*}{MoT}
& Conv.
& $\mathcal{O}(KF_H)$
& $\mathcal{O}(\mathcal{V}(B))$
& $\mathcal{O}(Rn_aKd_a\,T_vA)$ \\
& EE-VLA
& $\mathcal{O}(KF_E)$
& $0$
& $\mathcal{O}(Rn_aKd_a\,\gamma)$ \\
\bottomrule
\end{tabular}%
}
\vspace{2pt}
\begin{minipage}{\linewidth}
\footnotesize
$\alpha=d_a(d_c+Q)$;
$\gamma=d_a+L+2A+K$.
$F_H$ and $F_E$ denote per-camera visual-pathway costs.
\end{minipage}
\caption{\textbf{Incremental inference complexity for $K$ additional cameras.} $B=T_vK$ denotes the added VLM visual tokens.}
\label{tab:computational_complexity}
\end{wraptable}

We analyze the incremental computation incurred by $K$ additional camera views, as summarized in \Cref{tab:computational_complexity}. Let $T_v$ denote the number of VLM visual tokens introduced per additional camera, $B=T_vK$ the total number of added tokens, and $L$ the original VLM sequence length. In conventional multi-view processing, each additional image incurs the cost of the host visual encoder, $F_H$, and expands the VLM sequence from $L$ to $L+B$. For a Transformer with $n_v$ layers, hidden dimension $d_v$, and feed-forward width $f_v$, the resulting backbone overhead scales as $\mathcal{V}(B)=n_v[B(d_v^2+d_vf_v)+(2LB+B^2)d_v]$. In contrast, EE-VLA employs lightweight visual experts with substantially lower per-view cost ($F_E \ll F_H$), each producing a single compact token. This eliminates the incremental VLM backbone computation while reducing the cost of encoding additional views.
The action-side overhead depends on the host architecture. In cross-attention-based architectures such as GR00T~\citep{gr00tn1_2025}, EE-VLA reduces the additional conditioning tokens from $B$ to $K$, proportionally reducing the associated key/value projection and attention costs by a factor of $T_v=B/K$. In MoT-based architectures such as $\pi_{0.5}$~\citep{black2025pi05}, the incremental action-side costs of conventional processing and EE-VLA share a common factor $Rn_aKd_a$, with their remaining terms given by $T_vA$ and $d_a+L+2A+K$, respectively. By representing each additional view with a single compact token, EE-VLA reduces action-side computation even when these tokens participate in the full action-expert computation. Detailed derivations are provided in \Cref{app:complexity}.
The independent visual experts also enable flexible computation placement. They can execute centrally or be offloaded to peripheral devices near the cameras. With offloading, the central processor retains the original VLM and action-generation modules while receiving compact visual representations from the peripheral experts. This reduces central computational demand without changing the action-side integration mechanism.
%%%%%%%%%%%%%%%%%%%%%%%%%%%%%%%%%
% Tables and figures
%%%%%%%%%%%%%%%%%%%%%%%%%%%%%%%%%

\newcommand{\robocasaTableMain}{%
\begin{table}[t]
  \centering
  \footnotesize
  \setlength{\tabcolsep}{3pt}
  \begin{tabular*}{\columnwidth}{@{\extracolsep{\fill}}ll rrr@{}}
  \toprule
  \multicolumn{2}{@{}l}{\textbf{RoboCasa-GR1}} & \multicolumn{3}{c}{Number of cameras} \\
  \cmidrule(l){3-5}
  Model & \shortstack[l]{Extra\\cameras} & 1 & 3 & 5 \\
  \midrule
  GR00T N1.7 & Conv. & \textbf{51.2} & 51.9\textsubscript{+0.7} & 66.1\textsubscript{+14.9} \\
   & EE-VLA & -- & \textbf{57.8}\textsubscript{+6.6} & \textbf{66.3}\textsubscript{+15.1} \\
  \midrule
  $\pi_{0.5}$ & Conv. & \textbf{30.7} & \textbf{38.3}\textsubscript{+7.6} & 45.2\textsubscript{+14.5} \\
   & EE-VLA & -- & 38.1\textsubscript{+7.4} & \textbf{59.2}\textsubscript{+28.5} \\
  \bottomrule
  \end{tabular*}
    \caption{
    \textbf{RoboCasa-GR1 success (\%).}
    Mean over 24 tasks.
    Subscripts: gain over single-view; bold: best per model and camera count.
    Full per-task results: \Cref{tab:robocasa-gr1-success}.
    }
  \label{tab:robocasa-gr1-vlm}
\end{table}
}

\newcommand{\robocasaTableSuppBody}[1]{%
  \centering
  \fontsize{7.5pt}{8.5pt}\selectfont
  \setlength{\tabcolsep}{3pt}
  \begin{tabular*}{\textwidth}{@{\extracolsep{\fill}}l rrrrr rrrrr@{}}
  \toprule
  & \multicolumn{5}{c}{GR00T N1.7} & \multicolumn{5}{c}{$\pi_{0.5}$} \\
  \cmidrule(lr){2-6} \cmidrule(l){7-11}
  & \multicolumn{3}{c}{Conv.} & \multicolumn{2}{c}{EE-VLA} & \multicolumn{3}{c}{Conv.} & \multicolumn{2}{c}{EE-VLA} \\
  \cmidrule(lr){2-4} \cmidrule(lr){5-6} \cmidrule(lr){7-9} \cmidrule(l){10-11}
  Task \hfill Cameras: & 1 & 3 & 5 & 3 & 5 & 1 & 3 & 5 & 3 & 5 \\
  \midrule
  PnPBottleToCabinetClose & 54.0 & 62.0 & 70.6 & \textbf{76.0} & \textbf{76.0} & 34.0 & 60.0 & 60.0 & 46.0 & \textbf{76.0} \\
  PnPCanToDrawerClose & \textbf{76.0} & 66.0 & 64.0 & 66.0 & 74.0 & 36.0 & 54.0 & 52.0 & 36.0 & \textbf{72.0} \\
  PnPCupToDrawerClose & \textbf{48.0} & 38.0 & 44.0 & 38.0 & 41.2 & 32.0 & 30.0 & 26.0 & 28.0 & \textbf{46.0} \\
  PnPMilkToMicrowaveClose & 44.0 & 58.0 & 56.0 & 54.0 & \textbf{68.0} & 28.0 & 34.0 & 40.0 & 45.1 & \textbf{50.0} \\
  PnPPotatoToMicrowaveClose & 56.0 & \textbf{62.0} & 58.0 & 50.0 & 54.0 & 26.0 & 46.0 & 58.0 & 28.0 & \textbf{66.0} \\
  PnPWineToCabinetClose & 30.0 & \textbf{50.0} & 42.0 & 42.0 & 46.0 & 38.0 & 32.0 & 32.0 & \textbf{48.0} & 47.1 \\
  Novel: CuttingboardToBasket & 70.6 & 76.0 & 74.0 & 72.0 & \textbf{82.0} & 46.0 & 52.9 & 54.0 & 44.0 & \textbf{84.0} \\
  Novel: CuttingboardToCardboardbox & 58.8 & 64.0 & \textbf{84.0} & 62.0 & 76.0 & 28.0 & 32.0 & 46.0 & \textbf{48.0} & 38.0 \\
  Novel: CuttingboardToPan & 76.0 & 78.0 & 92.0 & 76.0 & \textbf{94.0} & 49.0 & 62.0 & 66.0 & 46.0 & \textbf{86.0} \\
  Novel: CuttingboardToPot & 56.0 & 66.0 & 68.6 & 60.0 & \textbf{80.0} & 32.0 & 42.0 & 52.0 & 42.0 & \textbf{74.0} \\
  Novel: CuttingboardToTieredbasket & 38.0 & 40.0 & \textbf{66.0} & 52.0 & 62.0 & 26.0 & 12.0 & \textbf{34.0} & 26.0 & 32.0 \\
  Novel: PlacematToBasket & 56.0 & 62.0 & \textbf{86.0} & 66.0 & 80.0 & 46.0 & 50.0 & 64.0 & 36.0 & \textbf{84.0} \\
  Novel: PlacematToBowl & 52.0 & 40.0 & 78.0 & 60.0 & \textbf{80.0} & 24.0 & 36.0 & 30.0 & 30.0 & \textbf{42.0} \\
  Novel: PlacematToPlate & 58.0 & 60.0 & 68.0 & 56.0 & \textbf{74.0} & 24.0 & 40.0 & 46.0 & 38.0 & \textbf{50.0} \\
  Novel: PlacematToTieredshelf & 24.0 & 26.0 & \textbf{40.0} & 34.0 & 34.0 & 8.0 & 6.0 & 6.0 & 18.0 & \textbf{24.0} \\
  Novel: PlateToBowl & 62.0 & 58.0 & \textbf{88.0} & 62.0 & 64.0 & 28.0 & 30.0 & 54.0 & 24.0 & \textbf{56.0} \\
  Novel: PlateToCardboardbox & 44.0 & 38.0 & \textbf{58.0} & 48.0 & 48.0 & 26.0 & 26.0 & 40.0 & 26.0 & \textbf{46.0} \\
  Novel: PlateToPan & 42.0 & 40.0 & 64.0 & 68.0 & \textbf{70.0} & 28.0 & 44.0 & 36.0 & 34.0 & \textbf{50.0} \\
  Novel: PlateToPlate & 58.0 & 44.0 & 72.0 & 66.0 & \textbf{74.0} & 32.0 & 48.0 & 46.0 & 60.0 & \textbf{86.3} \\
  Novel: TrayToCardboardbox & 36.0 & 46.0 & \textbf{74.0} & 60.0 & 68.0 & 26.0 & 38.0 & 62.0 & 48.0 & \textbf{70.0} \\
  Novel: TrayToPlate & 62.0 & 60.0 & \textbf{78.0} & 70.0 & 68.0 & 42.0 & 48.0 & 54.0 & 50.0 & \textbf{68.0} \\
  Novel: TrayToPot & 64.0 & 48.0 & 72.0 & 66.0 & \textbf{82.0} & 40.0 & 38.0 & 70.0 & 54.0 & \textbf{84.0} \\
  Novel: TrayToTieredbasket & 38.0 & 44.0 & 58.0 & 62.0 & \textbf{64.0} & 30.0 & 38.0 & 38.0 & 50.0 & \textbf{66.0} \\
  Novel: TrayToTieredshelf & 24.0 & 20.0 & \textbf{32.0} & 20.0 & \textbf{32.0} & 8.0 & 20.0 & 20.0 & 9.8 & \textbf{24.0} \\
    \midrule
    \textbf{Average}
    & 51.2 & 51.9 & 66.1 & 57.8 & \textbf{66.3}
    & 30.7 & 38.3 & 45.2 & 38.1 & \textbf{59.2} \\
    Gain
    & --
    & {\scriptsize +0.7}
    & {\scriptsize +14.9}
    & {\scriptsize +6.6}
    & {\scriptsize +15.1}
    & --
    & {\scriptsize +7.6}
    & {\scriptsize +14.5}
    & {\scriptsize +7.4}
    & {\scriptsize +28.5} \\
    \bottomrule
  \end{tabular*}

#1{\textbf{Per-task success rates (\%) on RoboCasa-GR1-Tabletop-Tasks~\citep{nvidia2025gr00tn1openfoundation}.}
Each task is evaluated over 50 episodes. The single-camera setting uses the head view; the three-camera setting adds left and right wrist views, and the five-camera setting further adds left and right shoulder views. Conv. processes all views through the VLM, whereas EE-VLA retains the single-camera baseline view in the VLM pathway and processes additional views through lightweight visual experts. ``Novel: X'' denotes the task PosttrainPnPNovelFromXSplitA in \citet{nvidia2025gr00tn1openfoundation}. Bold indicates the best result per row within each model.}

  \label{tab:robocasa-gr1-success}
}
\newcommand{\robocasaTableSupp}{%
\begin{table*}[t]
\robocasaTableSuppBody{\caption}
\end{table*}
}
\newcommand{\robocasaCamerasSuppHere}{%
\par\medskip
\noindent
\begin{minipage}[c]{0.36\textwidth}
  \centering
  \includegraphics[width=\linewidth]{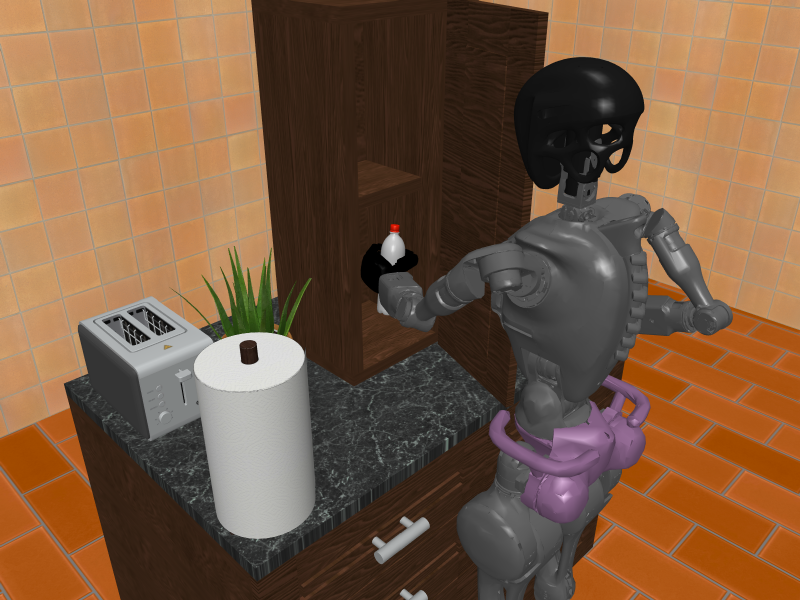}
    \captionof{figure}{\textbf{RoboCasa-GR1-Tabletop-Tasks simulation environment.} The GR1 robot performs the \texttt{PnPBottleToCabinetClose} task with the instruction ``pick up the bottled water, place it into the cabinet and close the cabinet''.}
  \label{fig:robocasa-gr1-scene}
\end{minipage}\hfill
\begin{minipage}[c]{0.6\textwidth}
  \centering
  \footnotesize
  \setlength{\tabcolsep}{3pt}
  \begin{tabular}{@{}lp{0.45\linewidth}cc@{}}
    \toprule
    Camera & Mount & FoV & Setups \\
    \midrule
    Head & \raggedright Mounted 13 cm forward of the head pitch joint, tilted downward toward the table & $50^\circ$ & 1, 3, 5 \tabularnewline
    Left / right wrist & \raggedright Mounted approximately 5 cm below each wrist, facing the fingertips; moves with the hand & $90^\circ$ & 3, 5 \tabularnewline
    Left / right shoulder & \raggedright Mounted near each shoulder and rigidly attached to the torso; moves with the waist & $77^\circ$ & 5 \tabularnewline
    \bottomrule
  \end{tabular}
\captionof{table}{\textbf{Camera configurations for RoboCasa-GR1-Tabletop-Tasks.}
All camera observations have a resolution of $256 \times 256$ at 20\,fps.
\texttt{FoV} denotes the vertical field of view.
The \texttt{Setups} column indicates the camera configurations in which each view is used.}
  \label{tab:robocasa-gr1-cameras}
\end{minipage}
\par\medskip
}
\newcommand{\robocasaTableSuppHere}{%
\robocasaCamerasSuppHere
\par\medskip
{\robocasaTableSuppBody{\captionof{table}}\par}
\medskip
}

\newcommand{\colosseumTableMain}{%
\begin{table}[t]
  \centering
  \footnotesize
  \setlength{\tabcolsep}{3pt}
  \begin{tabular*}{\columnwidth}{@{\extracolsep{\fill}}ll rrrr@{}}
  \toprule
  \multicolumn{2}{@{}l}{\textbf{ColosseumV2}} & \multicolumn{4}{c}{Number of cameras} \\
  \cmidrule(l){3-6}
  Model & \shortstack[l]{Extra\\cameras} & 1 & 2 & 3 & 4 \\
  \midrule
  GR00T N1.7 & Conv. & \textbf{49.0} & 57.0\textsubscript{+8.0} & 52.3\textsubscript{+3.3} & \textbf{58.8}\textsubscript{+9.8} \\
   & EE-VLA & -- & \textbf{58.3}\textsubscript{+9.3} & \textbf{54.7}\textsubscript{+5.7} & 54.2\textsubscript{+5.2} \\
  \midrule
  $\pi_{0.5}$ & Conv. & \textbf{44.9} & 54.5\textsubscript{+9.6} & \textbf{59.0}\textsubscript{+14.1} & 56.3\textsubscript{+11.4} \\
   & EE-VLA & -- & \textbf{54.9}\textsubscript{+10.0} & 57.1\textsubscript{+12.2} & \textbf{61.7}\textsubscript{+16.8} \\
  \bottomrule
  \end{tabular*}
    \caption{
    \textbf{ColosseumV2 success (\%).}
    Mean over 10 tasks.
    Subscripts: gain over single-view; bold: best per model and camera count.
    Full per-task results: \Cref{tab:colosseum-success}.
    }
  \label{tab:colosseum}
\end{table}
}

\newcommand{\colosseumTableSuppBody}[1]{%
  \centering
  \footnotesize
  \setlength{\tabcolsep}{3pt}
  \begin{tabular*}{\textwidth}{@{\extracolsep{\fill}}l rrrrrrr rrrrrrr@{}}
  \toprule
  & \multicolumn{7}{c}{GR00T N1.7} & \multicolumn{7}{c}{$\pi_{0.5}$} \\
  \cmidrule(lr){2-8} \cmidrule(l){9-15}
  & \multicolumn{4}{c}{Conv.} & \multicolumn{3}{c}{EE-VLA} & \multicolumn{4}{c}{Conv.} & \multicolumn{3}{c}{EE-VLA} \\
  \cmidrule(lr){2-5} \cmidrule(lr){6-8} \cmidrule(lr){9-12} \cmidrule(l){13-15}
  Task \hfill Cameras: & 1 & 2 & 3 & 4 & 2 & 3 & 4 & 1 & 2 & 3 & 4 & 2 & 3 & 4 \\
  \midrule
  LiftPot & 91.0 & 81.3 & 73.0 & 92.0 & 90.3 & 89.8 & \textbf{93.3} & 77.8 & 90.8 & 89.8 & 92.5 & 93.0 & 93.0 & \textbf{94.0} \\
  LiftTray & 82.3 & 91.8 & 89.3 & \textbf{94.3} & 90.0 & 71.5 & 90.5 & 88.3 & 94.5 & 96.0 & \textbf{98.0} & 86.8 & 76.3 & 91.5 \\
  PenCap & 3.3 & 3.0 & 3.3 & \textbf{7.3} & 5.5 & 4.0 & 4.5 & 14.3 & 6.3 & 14.0 & 8.0 & 13.3 & \textbf{20.5} & 19.5 \\
  PickBottle & 10.3 & 34.3 & 29.5 & \textbf{37.3} & 34.5 & \textbf{37.3} & 10.8 & 16.5 & 19.8 & 36.3 & 37.8 & 31.5 & \textbf{46.5} & 45.3 \\
  PickCube & 43.0 & 67.8 & 74.3 & 74.5 & \textbf{77.0} & 60.5 & 73.3 & 23.3 & 92.8 & \textbf{94.8} & 91.0 & 90.3 & 88.5 & 93.0 \\
  PourPot & 84.8 & 87.3 & 77.3 & 82.3 & 86.5 & \textbf{89.0} & 86.0 & 82.8 & 81.0 & 82.5 & 80.5 & 82.0 & \textbf{85.3} & 83.0 \\
  PushBox & \textbf{90.3} & 87.3 & 67.3 & 83.8 & 89.5 & 77.0 & 87.0 & 75.0 & 71.0 & \textbf{80.5} & 59.0 & 47.8 & 55.3 & 67.3 \\
  Stack3Cube & 0.0 & 0.5 & 0.8 & \textbf{1.3} & 0.5 & 1.0 & 0.3 & 0.8 & 1.0 & \textbf{3.3} & 1.5 & 1.3 & 1.0 & 2.0 \\
  StackCube & 12.5 & 32.3 & 23.8 & \textbf{35.3} & 24.8 & 31.0 & 23.8 & 28.0 & \textbf{39.3} & 37.8 & 31.5 & 20.8 & 25.5 & 28.0 \\
  Threading & 72.5 & 84.8 & 84.8 & 80.0 & 84.8 & \textbf{86.3} & 72.8 & 42.3 & 48.8 & 55.0 & 62.8 & 82.5 & 79.3 & \textbf{93.3} \\
    \midrule
    \textbf{Average}
    & 49.0 & 57.0 & 52.3 & \textbf{58.8} & 58.3 & 54.7 & 54.2
    & 44.9 & 54.5 & 59.0 & 56.3 & 54.9 & 57.1 & \textbf{61.7} \\
    Gain
    & --
    & {\scriptsize +8.0}
    & {\scriptsize +3.3}
    & {\scriptsize +9.8}
    & {\scriptsize +9.3}
    & {\scriptsize +5.7}
    & {\scriptsize +5.2}
    & --
    & {\scriptsize +9.6}
    & {\scriptsize +14.1}
    & {\scriptsize +11.4}
    & {\scriptsize +10.0}
    & {\scriptsize +12.2}
    & {\scriptsize +16.8} \\
    \bottomrule
  \end{tabular*}
  #1{\textbf{Per-task success rates (\%) on ColosseumV2 \citep{morgan2026colosseumv2}}
Results are averaged over two evaluations on different scenes ($2\times200$ episodes per task). The single-camera setting uses external1; the two-camera setting adds external2, followed by the left and right wrist views for three and four cameras, respectively. Conv. processes all views through the VLM, whereas EE-VLA retains the single-camera baseline view in the VLM pathway and processes additional views through lightweight visual experts. Bold indicates the best result per row within each model.}
  \label{tab:colosseum-success}
}
\newcommand{\colosseumTableSupp}{%
\begin{table*}[t]
\colosseumTableSuppBody{\caption}
\end{table*}
}

\newcommand{\colosseumCamerasSuppHere}{%
\par\medskip
\noindent
\begin{minipage}[c]{0.36\textwidth}
  \centering
  \includegraphics[width=\linewidth]{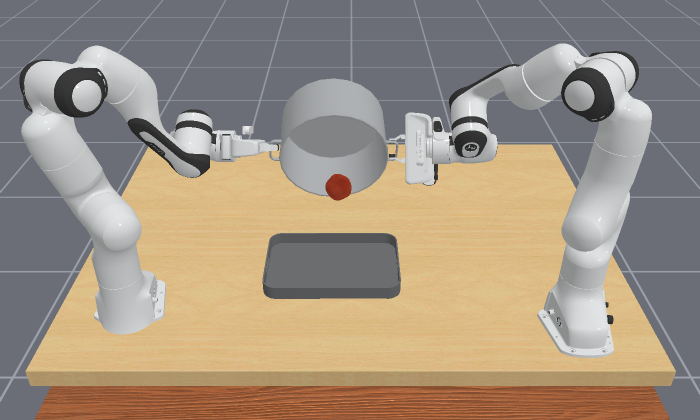}
\captionof{figure}{\textbf{ColosseumV2 simulation environment.}
Two Panda robot arms perform the \texttt{PourPot} task with the instruction
``lift the pot with both hands and pour its contents into the target container''.}
  \label{fig:colosseum-scene}
\end{minipage}\hfill
\begin{minipage}[c]{0.6\textwidth}
  \centering
  \footnotesize
  \setlength{\tabcolsep}{3pt}
  \begin{tabular}{@{}lp{0.45\linewidth}cc@{}}
    \toprule
    Camera & Mount & FoV & Setups \\
    \midrule
    External 1 & \raggedright Fixed in front of the table, 50–75 cm above the tabletop, facing the robot arms & $60^\circ$ & 1--4 \tabularnewline
    External 2 & \raggedright Fixed behind and between the arm bases, 50–75 cm above the tabletop, facing the workspace & $60^\circ$ & 2--4 \tabularnewline
    Left wrist & \raggedright Attached to the left gripper; moves with the gripper & $90^\circ$ & 3, 4 \tabularnewline
    Right wrist & \raggedright Attached to the right gripper; moves with the gripper & $90^\circ$ & 4 \tabularnewline
    \bottomrule
  \end{tabular}
\captionof{table}{\textbf{Camera configurations for ColosseumV2.}
External camera observations have a resolution of $224 \times 224$, while wrist camera observations have a resolution of $128 \times 128$, all at 20\,fps.
External camera poses vary slightly across tasks.
Left and right are defined from the viewpoint of external camera 1.
\texttt{FoV} denotes the vertical field of view.
The \texttt{Setups} column indicates the camera configurations in which each view is used.}
  \label{tab:colosseum-cameras}
\end{minipage}
\par\medskip
}
\newcommand{\colosseumTableSuppHere}{%
\colosseumCamerasSuppHere
\par\medskip
{\colosseumTableSuppBody{\captionof{table}}\par}
\medskip
}

\newcommand{\multiviewGrTableMain}{%
\begin{table}[t]
  \centering
  \footnotesize
  \setlength{\tabcolsep}{3pt}
  \begin{tabular*}{\columnwidth}{@{\extracolsep{\fill}}ll rrr@{}}
  \toprule
  \multicolumn{2}{@{}l}{\textbf{Out-Of-Sight Manipulation}} & \multicolumn{3}{c}{Number of cameras} \\
  \cmidrule(l){3-5}
  Model & \shortstack[l]{Extra\\cameras} & 1 & 3 & 5 \\
  \midrule
  GR00T N1.7 & Conv. & \textbf{9.8} & \textbf{22.8}\textsubscript{+13.0} & \textbf{37.2}\textsubscript{+27.4} \\
   & EE-VLA & -- & 22.0\textsubscript{+12.2} & 35.6\textsubscript{+25.8} \\
  \midrule
  $\pi_{0.5}$ & Conv. & \textbf{11.2} & 22.6\textsubscript{+11.4} & 42.4\textsubscript{+31.2} \\
   & EE-VLA & -- & \textbf{26.0}\textsubscript{+14.8} & \textbf{51.2}\textsubscript{+40.0} \\
  \bottomrule
  \end{tabular*}
    \caption{
    \textbf{OoS-Bench success (\%).}
    Mean over five tasks.
    Subscripts: gain over single-view; bold: best per model and camera count.
    Full per-task results: \Cref{tab:multiview_gr1_6task-success}.
    }
  \label{tab:multiview_gr1_6task}
\end{table}
}

\newcommand{\multiviewGrTableSuppBody}[1]{%
  \centering
  \footnotesize
  \setlength{\tabcolsep}{3pt}
  \begin{tabular*}{\textwidth}{@{\extracolsep{\fill}}l rrrrr rrrrr@{}}
  \toprule
  & \multicolumn{5}{c}{GR00T N1.7} & \multicolumn{5}{c}{$\pi_{0.5}$} \\
  \cmidrule(lr){2-6} \cmidrule(l){7-11}
  & \multicolumn{3}{c}{Conv.} & \multicolumn{2}{c}{EE-VLA} & \multicolumn{3}{c}{Conv.} & \multicolumn{2}{c}{EE-VLA} \\
  \cmidrule(lr){2-4} \cmidrule(lr){5-6} \cmidrule(lr){7-9} \cmidrule(l){10-11}
  Task \hfill Cameras: & 1 & 3 & 5 & 3 & 5 & 1 & 3 & 5 & 3 & 5 \\
  \midrule
  StopRollingCan & 20.0 & 48.0 & 64.0 & 51.0 & \textbf{71.0} & 11.0 & 34.0 & \textbf{64.0} & 34.0 & \textbf{64.0} \\
  StopRollingBall & 12.0 & 48.0 & 52.0 & 41.0 & \textbf{58.0} & 15.0 & 38.0 & 53.0 & 34.0 & \textbf{56.0} \\
  PopDrawerBox & 11.0 & 3.0 & \textbf{43.0} & 8.0 & 25.0 & 11.0 & 16.0 & \textbf{52.0} & 11.0 & 47.0 \\
  LightUpButtonBox & 3.0 & 2.0 & 1.0 & 1.0 & \textbf{9.0} & 9.0 & 7.0 & 19.0 & 7.0 & \textbf{27.0} \\
  DropBlockDoor & 3.0 & 13.0 & \textbf{26.0} & 9.0 & 15.0 & 10.0 & 18.0 & 24.0 & 44.0 & \textbf{62.0} \\

    \midrule
    \textbf{Average}
    & 9.8 & 22.8 & \textbf{37.2} & 22.0 & 35.6
    & 11.2 & 22.6 & 42.4 & 26.0 & \textbf{51.2} \\
    Gain
    & --
    & {\scriptsize +13.0}
    & {\scriptsize +27.4}
    & {\scriptsize +12.2}
    & {\scriptsize +25.8}
    & --
    & {\scriptsize +11.4}
    & {\scriptsize +31.2}
    & {\scriptsize +14.8}
    & {\scriptsize +40.0} \\
    \bottomrule

  \end{tabular*}

#1{\textbf{Per-task success rates (\%) on OoS-Bench.}
Each task is evaluated over 100 episodes. The single-camera setting uses the head view; the three- and five-camera settings add two and four task-specific views, respectively. Conv. processes all views through the VLM, whereas EE-VLA retains the single-camera baseline view in the VLM pathway and processes additional views through lightweight visual experts. Bold indicates the best result per row within each model.}

  \label{tab:multiview_gr1_6task-success}
}
\newcommand{\multiviewGrTableSupp}{%
\begin{table*}[t]
\multiviewGrTableSuppBody{\caption}
\end{table*}
}

\newcommand{\multiviewGrCamerasSuppHere}{%
\par\medskip
\noindent
\begin{minipage}[c]{0.33\textwidth}
  \centering
  \includegraphics[width=\linewidth]{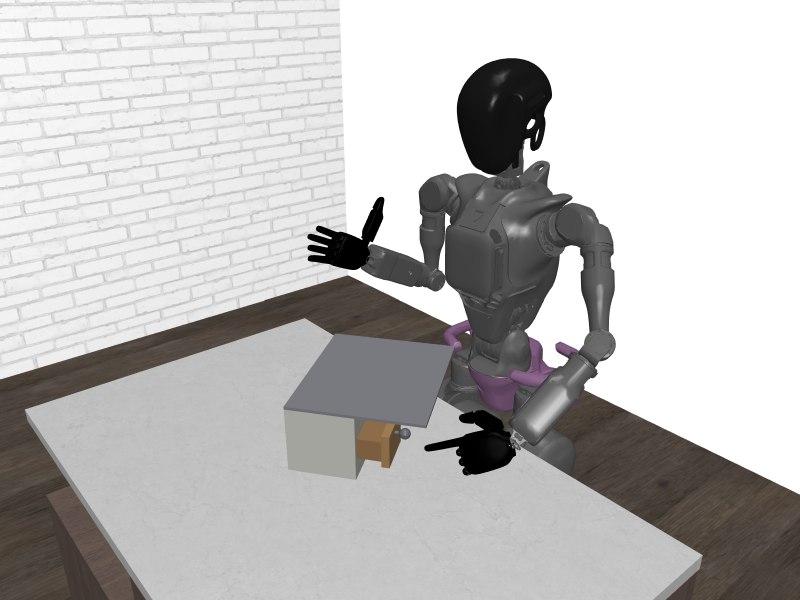}
\captionof{figure}{\textbf{Out-of-Sight Manipulation Benchmark (OoS-Bench) simulation environment.}
The GR1 robot performs the \texttt{PopDrawerBox} task with the instruction ``push the drawer that pops open back in''.}
  \label{fig:oos-scene}
\end{minipage}\hfill
\begin{minipage}[c]{0.64\textwidth}
  \centering
  \footnotesize
  \setlength{\tabcolsep}{3pt}
  \begin{tabularx}{\linewidth}{@{}
    >{\raggedright\arraybackslash}p{0.22\linewidth}
    >{\raggedright\arraybackslash}X
    c
    >{\raggedright\arraybackslash}p{0.27\linewidth}
  @{}}
\toprule
Camera & Mount & FoV & Used in (Setups) \\
\midrule

Ego &
\raggedright Mounted on the robot's head, facing downward toward the workspace &
$77^\circ$ &
\raggedright All tasks (1, 3, 5) \tabularnewline

Diagonal &
\raggedright Mounted on both sides of the robot base at shoulder height, angled $30^\circ$ outward from the robot's forward direction and $20^\circ$ downward &
$45^\circ$ &
\raggedright StopRollingCan, StopRollingBall (3, 5) \tabularnewline

Lateral &
\raggedright Mounted on both sides of the robot base at shoulder height, angled $90^\circ$ outward from the robot's forward direction and $20^\circ$ downward &
$70^\circ$ &
\raggedright StopRollingCan, StopRollingBall (5) \tabularnewline

Wrist-under &
\raggedright Mounted approximately 5\,cm below each wrist, facing the fingertips &
$90^\circ$ &
\raggedright PopDrawer, DropBlock (3, 5) \tabularnewline

Wrist-inner &
\raggedright Mounted on each hand, behind and below the pointing fingertip &
$77^\circ$ &
\raggedright LightUpButton (3, 5) \tabularnewline

Bilateral &
\raggedright Mounted on both sides of the robot base, 20\,cm laterally from the center at approximately elbow height &
$60^\circ$ &
\raggedright PopDrawer, LightUpButton (5) \tabularnewline

Right-low / Right-high &
\raggedright Mounted on the robot base near the right shoulder, 20\,cm below and above shoulder height, respectively &
$70^\circ$ &
\raggedright DropBlock (5) \tabularnewline

\bottomrule
\end{tabularx}
\captionof{table}{\textbf{Camera configurations for OoS-Bench.}
All camera observations have a resolution of $256 \times 256$ at 20\,fps.
Except for Ego, each camera entry represents a pair of views.
\texttt{FoV} denotes the vertical field of view.
The \texttt{Used in (Setups)} column indicates the tasks and camera counts for which each camera is used.}
  \label{tab:oos-cameras}
\end{minipage}
\par\medskip
}
\newcommand{\multiviewGrTableSuppHere}{%
\multiviewGrCamerasSuppHere
\par\medskip
{\multiviewGrTableSuppBody{\captionof{table}}\par}
\medskip
}

\newcommand{\jetsonLatencyMain}{%
\begin{figure*}[t]
  \centering
  \includegraphics[width=\textwidth]{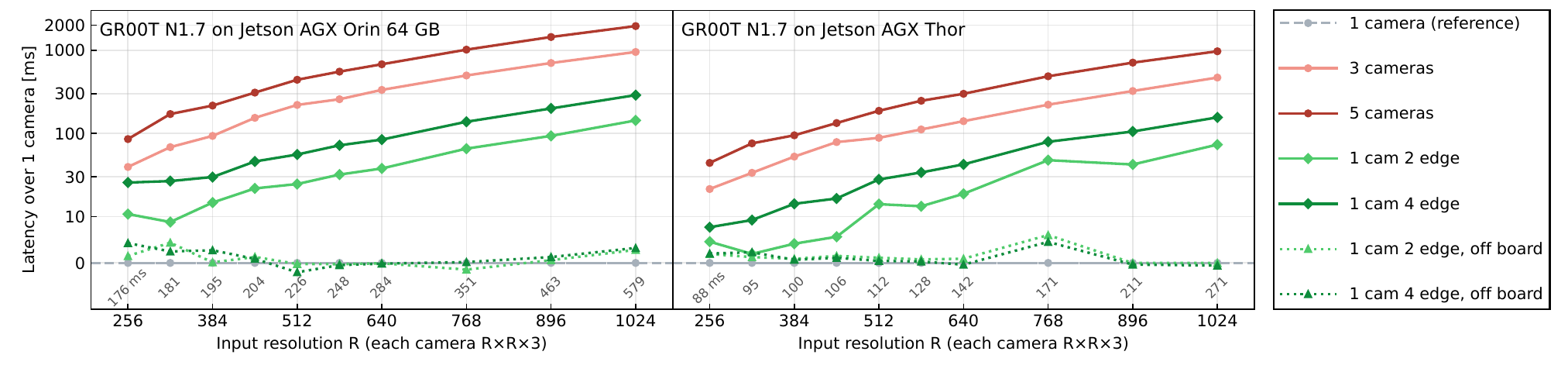}
    \caption{
    \textbf{Inference latency overhead from additional cameras.}
    GR00T N1.7 on Jetson AGX Orin (left) and Thor (right), relative to single-camera inference.
    Red: conventional multi-view processing; green: EE-VLA with concurrent on-device experts (solid) or offboard experts (dotted).
    Full results: \Cref{tab:jetson-latency-full}.
    }
  \label{fig:latency-groot}
\end{figure*}
}
\newcommand{\jetsonLatencySuppBody}[1]{%
  \centering
  \footnotesize
  \setlength{\tabcolsep}{3pt}
  \begin{tabular*}{\textwidth}{@{\extracolsep{\fill}}l rrr rr rr@{}}
  \toprule
   & \multicolumn{3}{c}{Conv.} & \multicolumn{4}{c}{EE-VLA} \\
  \cmidrule(lr){2-4} \cmidrule(l){5-8}
   & & & & \multicolumn{2}{c}{Onboard} & \multicolumn{2}{c}{Offboard} \\
  \cmidrule(lr){5-6} \cmidrule(l){7-8}
  Input \hfill Cameras: & 1 & 3 & 5 & 3 & 5 & 3 & 5 \\
  \midrule
  \multicolumn{8}{@{}l}{\textbf{(a) GR00T N1.7, Jetson AGX Orin}} \\
  $256{\times}256{\times}3$ & 176 & 216 & 262 & 187 & 202 & 178 & 180 \\
  $320{\times}320{\times}3$ & 181 & 250 & 352 & 190 & 208 & 186 & 184 \\
  $384{\times}384{\times}3$ & 195 & 288 & 411 & 210 & 225 & 195 & 198 \\
  $448{\times}448{\times}3$ & 204 & 358 & 513 & 226 & 250 & 205 & 205 \\
  $512{\times}512{\times}3$ & 227 & 446 & 667 & 251 & 282 & 226 & 225 \\
  $576{\times}576{\times}3$ & 249 & 506 & 801 & 281 & 320 & 248 & 248 \\
  $640{\times}640{\times}3$ & 284 & 617 & 961 & 322 & 368 & 284 & 284 \\
  $768{\times}768{\times}3$ & 351 & 847 & 1365 & 417 & 489 & 350 & 351 \\
  $896{\times}896{\times}3$ & 463 & 1164 & 1902 & 557 & 663 & 464 & 465 \\
  $1024{\times}1024{\times}3$ & 579 & 1530 & 2525 & 722 & 867 & 582 & 582 \\
  \midrule
  \multicolumn{8}{@{}l}{\textbf{(b) GR00T N1.7, Jetson AGX Thor}} \\
  $256{\times}256{\times}3$ & 88 & 110 & 133 & 93 & 96 & 90 & 90 \\
  $320{\times}320{\times}3$ & 95 & 128 & 171 & 97 & 104 & 96 & 97 \\
  $384{\times}384{\times}3$ & 100 & 152 & 194 & 104 & 114 & 100 & 100 \\
  $448{\times}448{\times}3$ & 106 & 184 & 239 & 111 & 122 & 107 & 107 \\
  $512{\times}512{\times}3$ & 112 & 200 & 299 & 126 & 140 & 113 & 112 \\
  $576{\times}576{\times}3$ & 128 & 239 & 374 & 141 & 162 & 128 & 128 \\
  $640{\times}640{\times}3$ & 142 & 282 & 441 & 161 & 185 & 143 & 142 \\
  $768{\times}768{\times}3$ & 171 & 392 & 656 & 218 & 250 & 177 & 175 \\
  $896{\times}896{\times}3$ & 211 & 534 & 919 & 254 & 317 & 211 & 211 \\
  $1024{\times}1024{\times}3$ & 272 & 740 & 1240 & 345 & 427 & 271 & 271 \\
  \midrule
  \multicolumn{8}{@{}l}{\textbf{(c) $\pi_{0.5}$, Jetson AGX Orin}} \\
  $256{\times}256{\times}3$ & 450 & 666 & 901 & 459 & 477 & 452 & 454 \\
  $320{\times}320{\times}3$ & 504 & 818 & 1234 & 520 & 537 & 505 & 506 \\
  $384{\times}384{\times}3$ & 572 & 1057 & 1720 & 590 & 611 & 575 & 576 \\
  $448{\times}448{\times}3$ & 641 & 1379 & 2319 & 664 & 689 & 645 & 645 \\
  $512{\times}512{\times}3$ & 740 & 1783 & 3037 & 776 & 804 & 754 & 750 \\
  $576{\times}576{\times}3$ & 846 & 2259 & 4115 & 892 & 927 & 861 & 857 \\
  $640{\times}640{\times}3$ & 984 & 2833 & 5584 & 1037 & 1079 & 1001 & 997 \\
  $768{\times}768{\times}3$ & 1346 & 4402 & 9065 & 1433 & 1493 & 1373 & 1364 \\
  $896{\times}896{\times}3$ & 1823 & 7212 & 15681 & 1942 & 2025 & 1856 & 1847 \\
  $1024{\times}1024{\times}3$ & 2421 & 10307 & OOM & 2588 & 2707 & 2458 & 2446 \\
  \midrule
  \multicolumn{8}{@{}l}{\textbf{(d) $\pi_{0.5}$, Jetson AGX Thor}} \\
  $256{\times}256{\times}3$ & 194 & 259 & 342 & 207 & 216 & 199 & 199 \\
  $320{\times}320{\times}3$ & 224 & 358 & 507 & 234 & 242 & 228 & 227 \\
  $384{\times}384{\times}3$ & 244 & 429 & 759 & 257 & 269 & 251 & 251 \\
  $448{\times}448{\times}3$ & 261 & 564 & 1042 & 275 & 289 & 269 & 267 \\
  $512{\times}512{\times}3$ & 290 & 732 & 1336 & 309 & 329 & 299 & 297 \\
  $576{\times}576{\times}3$ & 343 & 964 & 1827 & 369 & 389 & 355 & 353 \\
  $640{\times}640{\times}3$ & 426 & 1197 & 2626 & 461 & 487 & 439 & 437 \\
  $768{\times}768{\times}3$ & 546 & 1968 & 4469 & 605 & 640 & 563 & 559 \\
  $896{\times}896{\times}3$ & 759 & 3325 & 8216 & 839 & 886 & 776 & 773 \\
  $1024{\times}1024{\times}3$ & 1047 & 5161 & 11996 & 1149 & 1214 & 1066 & 1060 \\
  \bottomrule
  \end{tabular*}

#1{\textbf{Inference latency (ms) on NVIDIA Jetson platforms.}
GR00T N1.7 (a, b) and $\pi_{0.5}$ (c, d) are evaluated on Jetson AGX Orin (a, c) and Thor (b, d) across input resolutions and camera counts. Latency is averaged over at least 20 timed calls after 10 warm-up calls at batch size 1, using 4 denoising steps for GR00T N1.7 and 10 for $\pi_{0.5}$. Conv. processes all views through the VLM, whereas EE-VLA retains the single-camera baseline view in the VLM pathway and processes additional views through lightweight visual experts. In the onboard setting, the experts run concurrently with the VLM on the same device using separate CUDA streams. In the offboard setting, the experts run on peripheral devices and transmit compact visual tokens to the central device; this setting is emulated by measuring central-side latency without peripheral encoding or communication overhead. OOM denotes out of memory.}

  \label{tab:jetson-latency-full}
  \label{tab:jetson-latency}
}
\newcommand{\jetsonLatencySupp}{%
\begin{table*}[t]
\jetsonLatencySuppBody{\caption}
\end{table*}
}
\newcommand{\jetsonLatencySuppHere}{%
\par\medskip
{\jetsonLatencySuppBody{\captionof{table}}\par}
\medskip
}

\newcommand{\efficiencyMain}{%
\begin{figure}[t]
  \centering
  \includegraphics[width=0.8\columnwidth]{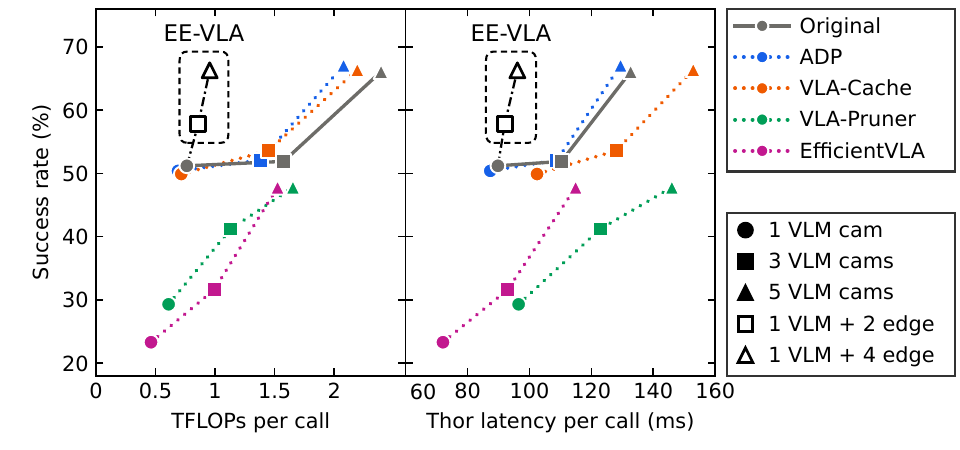}
    \caption{
    \textbf{Success--efficiency trade-off on RoboCasa-GR1.}
    GR00T N1.7 success rate versus inference FLOPs (left) and Jetson Thor latency (right).
    Open markers represent EE-VLA, while filled markers represent conventional multi-view processing and existing VLA acceleration methods.
    Full results: \Cref{tab:eff_methods}.
    }
  \label{fig:eff_methods}
\end{figure}
}

\newcommand{\efficiencySuppBody}[1]{%
  \centering
  \footnotesize
  \setlength{\tabcolsep}{3pt}
  \begin{tabular*}{\textwidth}{@{\extracolsep{\fill}}l rrr rrr rrr@{}}
  \toprule
  \textbf{GR00T N1.7} & \multicolumn{3}{c}{1 camera} & \multicolumn{3}{c}{3 cameras} & \multicolumn{3}{c}{5 cameras} \\
  \cmidrule(lr){2-4} \cmidrule(lr){5-7} \cmidrule(l){8-10}
  Method & SR (\%) & TFLOPs & ms & SR (\%) & TFLOPs & ms & SR (\%) & TFLOPs & ms \\
  \midrule
  Conv. & \textbf{51.2} & 0.76 & 89.8 & 51.9 & 1.58 & 110.4 & 66.1 & 2.39 & 132.7 \\
  ADP & 50.4 & 0.69 & 87.4 & 52.1 & 1.38 & 108.9 & \textbf{67.1} & 2.08 & 129.4 \\
  VLA-Cache & 49.9 & 0.72 & 102.5 & 53.6 & 1.45 & 128.1 & 66.4 & 2.19 & 152.9 \\
  VLA-Pruner & 29.3 & 0.61 & 96.5 & 41.2 & 1.13 & 122.8 & 47.8 & 1.65 & 146.0 \\
  EfficientVLA & 23.3 & \textbf{0.46} & \textbf{72.1} & 31.6 & 0.99 & 93.0 & 47.8 & 1.52 & 114.9 \\
  \midrule
  EE-VLA & -- & -- & -- & \textbf{57.8} & \textbf{0.86} & \textbf{92.0} & 66.3 & \textbf{0.95} & \textbf{96.1} \\
  \bottomrule
  \end{tabular*}

#1{\textbf{Comparison with existing efficient VLA methods on RoboCasa-GR1-Tabletop-Tasks.}
We compare success rates (\%), inference computation (TFLOPs), and latency (ms) using GR00T N1.7. The results are also plotted in \Cref{fig:eff_methods}. ADP~\citep{pei2026adp}, VLA-Cache~\citep{xu2025vlacache}, VLA-Pruner~\citep{liu2025vlapruner}, and EfficientVLA~\citep{yang2025efficientvla} are applied to GR00T N1.7 models trained with conventional multi-view processing for each camera configuration. Success rates are averaged over all 24 tasks, and inference latency is measured on Jetson AGX Thor at batch size 1 with 4 denoising steps. Conv. processes all views through the VLM, whereas EE-VLA retains the single-camera baseline view in the VLM pathway and processes additional views through lightweight visual experts running concurrently on the same device. Bold indicates the highest success rate and lowest inference computation and latency for each camera configuration.}

  \label{tab:eff_methods}
}
\newcommand{\efficiencySupp}{%
\begin{table*}[t]
\efficiencySuppBody{\caption}
\end{table*}
}
\newcommand{\efficiencySuppHere}{%
\par\medskip
{\efficiencySuppBody{\captionof{table}}\par}
\medskip
}

\newcommand{\robocasaBlackoutTableMain}{%
\begin{table}[t]
  \centering
  \footnotesize
  \setlength{\tabcolsep}{3pt}
  \begin{tabular*}{\columnwidth}{@{\extracolsep{\fill}}ll rrr@{}}
  \toprule
  \multicolumn{2}{@{}l}{\textbf{RoboCasa-GR1: camera blackout}} & \multicolumn{3}{c}{Number of cameras} \\
  \cmidrule(l){3-5}
  Model & Method & 1 & 3 & 5 \\
  \midrule
  GR00T N1.7 & Conv. & \textbf{36.5} & 41.8\textsubscript{+5.3} & \textbf{66.1}\textsubscript{+29.6} \\
   & EE-VLA & -- & \textbf{42.6}\textsubscript{+6.1} & 64.2\textsubscript{+27.7} \\
  \bottomrule
  \end{tabular*}
    \caption{
    \textbf{RoboCasa-GR1 success under camera blackouts (\%).}
    Head-view observations are masked for 2\,s with probability 0.25.
    Subscripts: percentage-point gains over single-view; bold: best per camera count.
    Full per-task results: \Cref{tab:robocasa-gr1-blackout-success}.
    }
  \label{tab:robocasa-gr1-blackout}
\end{table}
}

\newcommand{\robocasaBlackoutTableSuppBody}[1]{%
  \centering
  \footnotesize
  \begin{tabular*}{\textwidth}{@{\extracolsep{\fill}}l rrrrr@{}}
  \toprule
  & \multicolumn{5}{c}{GR00T N1.7} \\
  \cmidrule(l){2-6}
  & \multicolumn{3}{c}{Conv.} & \multicolumn{2}{c}{EE-VLA} \\
  \cmidrule(lr){2-4} \cmidrule(l){5-6}
  Task \hfill Cameras: & 1 & 3 & 5 & 3 & 5 \\
  \midrule
  PnPBottleToCabinetClose & 46.0 & 48.0 & 56.0 & 62.0 & \textbf{72.0} \\
  PnPCanToDrawerClose & 44.0 & 54.0 & 60.0 & \textbf{64.0} & \textbf{64.0} \\
  PnPCupToDrawerClose & 25.5 & 32.0 & 40.0 & 40.0 & \textbf{54.0} \\
  PnPMilkToMicrowaveClose & 46.0 & 66.0 & \textbf{68.0} & 52.0 & 62.0 \\
  PnPPotatoToMicrowaveClose & 44.0 & 46.0 & \textbf{58.8} & 34.0 & 48.0 \\
  PnPWineToCabinetClose & 16.0 & 49.0 & \textbf{56.0} & 50.0 & 50.0 \\
  Novel: CuttingboardToBasket & 52.0 & 66.0 & \textbf{88.0} & 56.0 & 74.0 \\
  Novel: CuttingboardToCardboardbox & 46.0 & \textbf{72.0} & 66.0 & 52.0 & 66.0 \\
  Novel: CuttingboardToPan & 60.0 & 60.0 & \textbf{90.0} & 60.0 & \textbf{90.0} \\
  Novel: CuttingboardToPot & 36.0 & 46.0 & 80.0 & 26.0 & \textbf{82.0} \\
  Novel: CuttingboardToTieredbasket & 25.5 & 36.0 & \textbf{68.0} & 28.0 & 50.0 \\
  Novel: PlacematToBasket & 42.0 & 56.0 & \textbf{86.0} & 44.0 & 84.0 \\
  Novel: PlacematToBowl & 44.0 & 44.0 & \textbf{70.0} & 48.0 & 64.0 \\
  Novel: PlacematToPlate & 40.0 & 42.0 & \textbf{70.0} & 44.0 & 62.0 \\
  Novel: PlacematToTieredshelf & 20.0 & 18.0 & \textbf{42.0} & 12.0 & \textbf{42.0} \\
  Novel: PlateToBowl & 46.0 & 40.0 & \textbf{80.0} & 40.0 & 64.0 \\
  Novel: PlateToCardboardbox & 30.0 & 28.0 & \textbf{56.0} & 40.0 & 48.0 \\
  Novel: PlateToPan & 32.0 & 24.0 & \textbf{62.0} & 32.0 & 52.0 \\
  Novel: PlateToPlate & 46.0 & 44.0 & 68.0 & 50.0 & \textbf{76.0} \\
  Novel: TrayToCardboardbox & 30.0 & 30.0 & 74.0 & 50.0 & \textbf{82.0} \\
  Novel: TrayToPlate & 28.0 & 42.0 & \textbf{78.0} & 58.0 & \textbf{78.0} \\
  Novel: TrayToPot & 44.0 & 22.0 & 70.0 & 44.0 & \textbf{86.0} \\
  Novel: TrayToTieredbasket & 26.0 & 30.0 & 66.0 & 32.0 & \textbf{70.0} \\
  Novel: TrayToTieredshelf & 8.0 & 8.0 & \textbf{34.0} & 4.0 & 22.0 \\

\midrule
\textbf{Average}
& 36.5 & 41.8 & \textbf{66.1} & 42.6 & 64.2 \\
Gain
& --
& {\scriptsize +5.3}
& {\scriptsize +29.6}
& {\scriptsize +6.1}
& {\scriptsize +27.7} \\
\bottomrule

  \end{tabular*}
#1{\textbf{Per-task success rates (\%) on RoboCasa-GR1-Tabletop-Tasks under camera blackouts.}
We evaluate GR00T N1.7 over 50 episodes per task, with head-view observations masked for 2\,s with probability 0.25. The single-camera baseline uses the head view, while the three- and five-camera configurations additionally use wrist and shoulder views, respectively. Conv. processes all views through the VLM, whereas EE-VLA processes the additional views through lightweight visual experts while retaining the head view in the VLM pathway. Bold indicates the best result per row.}

  \label{tab:robocasa-gr1-blackout-success}
}
\newcommand{\robocasaBlackoutTableSupp}{%
\begin{table*}[t]
\robocasaBlackoutTableSuppBody{\caption}
\end{table*}
}
\newcommand{\robocasaBlackoutTableSuppHere}{%
\par\medskip
{\robocasaBlackoutTableSuppBody{\captionof{table}}\par}
\medskip
}

\newcommand{\policyLearningMain}{%
\begin{figure*}[t]
  \centering
  \includegraphics[width=\textwidth]{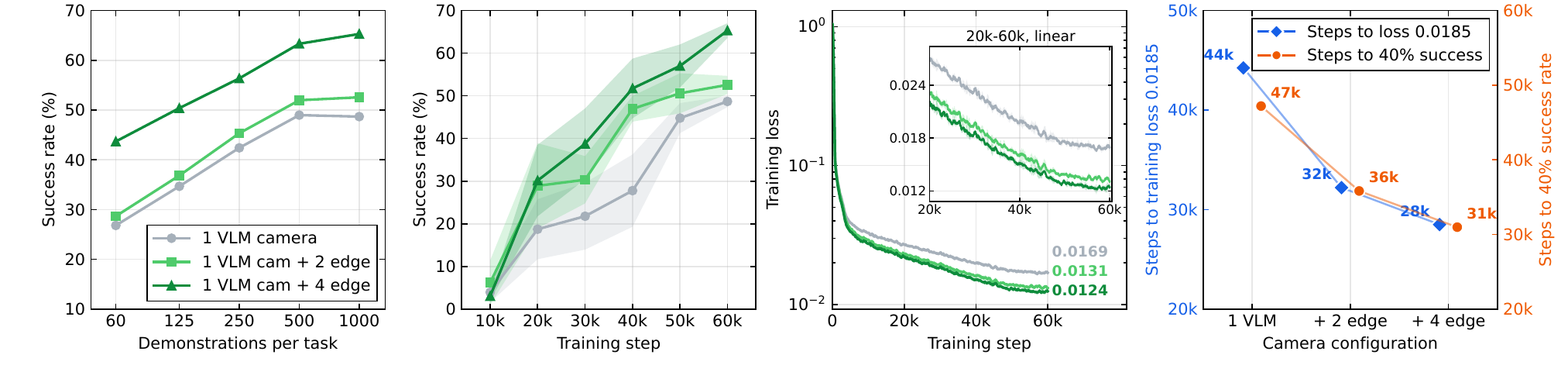}
    \caption{
    \textbf{Multi-view benefits for policy learning.}
    (a) Success rate versus demonstrations per task.
    (b) Success rate and (c) training loss versus training steps.
    (d) Steps to reach 40\% success rate or 0.0185 training loss.
    }
  \label{fig:policy-learning}
\end{figure*}
}

%%%%%%%%%%%%%%%%%%%%%%%%%%%%%%%%%
% Experiments
%%%%%%%%%%%%%%%%%%%%%%%%%%%%%%%%%

\section{Experiments}
\label{sec:experiments}

We evaluate EE-VLA along three dimensions: multi-view manipulation performance across tasks and VLA architectures, computational efficiency during training and embedded inference, and the effects of complementary viewpoints on robustness, learning, and action prediction.

\subsection{Multi-View Manipulation Performance}
\label{sec:exp:performance}
{\robocasaTableSuppBody{\captionof{table}}\par} % S2: per-task success
{\colosseumTableSuppBody{\captionof{table}}\par} % S4: per-task success
{\multiviewGrTableSuppBody{\captionof{table}}\par} % S5: per-task success

We evaluate EE-VLA on \textit{RoboCasa-GR1-Tabletop-Tasks} \citep{nvidia2025gr00tn1openfoundation}, \textit{ColosseumV2} \citep{morgan2026colosseumv2}, and our \textit{Out-of-Sight Manipulation Benchmark (OoS-Bench)} using GR00T N1.7 \citep{gr00tn1_2025} and $\pi_{0.5}$ \citep{black2025pi05}. We compare single-view processing, conventional full multi-view processing, and EE-VLA. Under each multi-view camera configuration, the latter two approaches receive the same observations but differ in how additional views are encoded and integrated: full multi-view processing routes them through the VLM, whereas EE-VLA uses lightweight visual edge experts and action-side integration.

% \vspace{-0.1in}
\begin{wrapfigure}{r}{\cvprcolumnwidth}
    \centering
    \includegraphics[width=\linewidth]{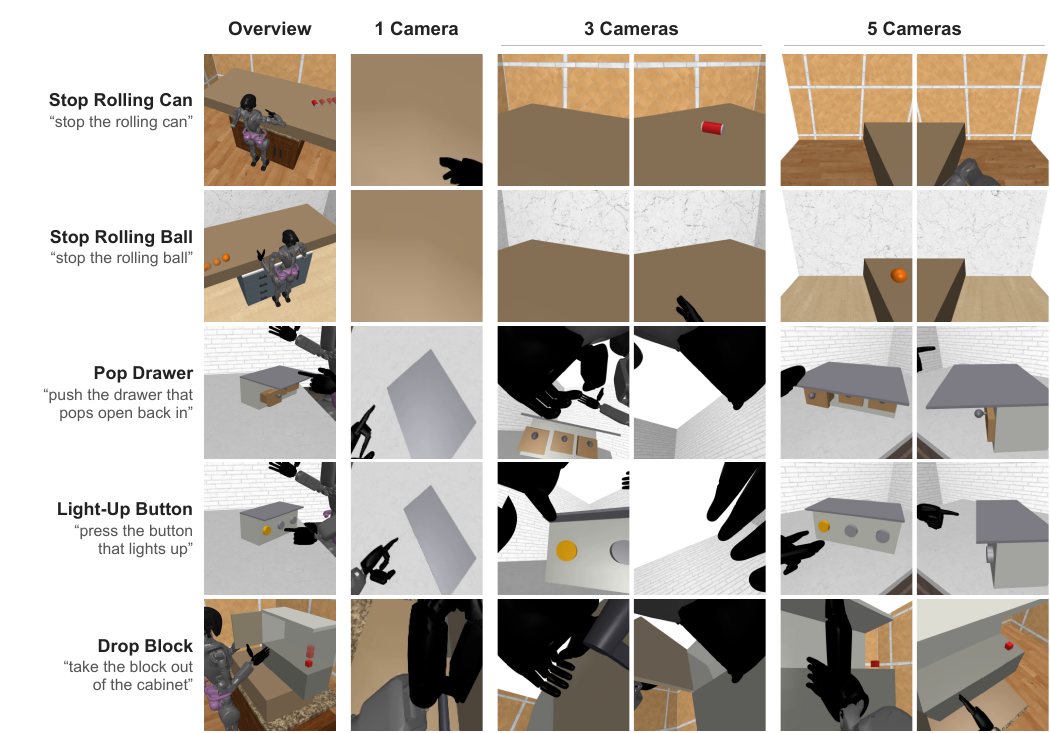}
    \caption{\textbf{Out-of-Sight Manipulation Benchmark (OoS-Bench).} Manipulation tasks involving occlusions and limited visibility, where additional camera views provide complementary information that is difficult to observe from a single viewpoint. See \Cref{sec:oos_bench} for detailed task descriptions
    and the evaluation protocol.}
    \label{fig:OoS-Bench}
\end{wrapfigure}

\noindent\textbf{RoboCasa-GR1-Tabletop-Tasks.}
We evaluate 24 tabletop manipulation tasks with 50 episodes per task.
As shown in \Cref{tab:robocasa-gr1-success}, increasing the number of camera views consistently improves average success rates for both conventional full multi-view processing and EE-VLA across the two VLA architectures.
With five cameras, EE-VLA achieves 66.3\% success with GR00T N1.7 and 59.2\% with $\pi_{0.5}$, substantially improving over their respective single-view baselines (51.2\% and 30.7\%).
Compared with conventional full multi-view processing, EE-VLA achieves comparable performance with GR00T N1.7 (66.3\% vs.\ 66.1\%) and higher performance with $\pi_{0.5}$ (59.2\% vs.\ 45.2\%).

\noindent\textbf{ColosseumV2.}
To assess performance in a different manipulation environment, we evaluate 10 bimanual tasks on ColosseumV2.
As shown in \Cref{tab:colosseum-success}, EE-VLA improves over the respective single-view baselines by 5.2--9.3 percentage points with GR00T N1.7 and 10.0--16.8 points with $\pi_{0.5}$ across the evaluated multi-view configurations.
EE-VLA also outperforms conventional full multi-view processing in four of the six configurations, with the largest improvement observed for four-camera $\pi_{0.5}$ (61.7\% vs.\ 56.3\%).

\noindent\textbf{Out-of-Sight Manipulation Benchmark.}
To investigate the benefits of complementary viewpoints in scenarios not explicitly evaluated by RoboCasa-GR1-Tabletop-Tasks, we introduce the Out-of-Sight Manipulation Benchmark (OoS-Bench).
Using the same robot embodiment, OoS-Bench comprises five manipulation tasks in which task-relevant information is occluded or difficult to observe from a single viewpoint (\Cref{fig:OoS-Bench}).
As shown in \Cref{tab:multiview_gr1_6task-success}, the benefits of additional viewpoints are particularly evident in these visibility-constrained tasks, with both multi-view approaches substantially outperforming their single-view baselines.
With GR00T N1.7, success rates increase from 9.8\% with one camera to 22.0\% and 35.6\% with three and five cameras using EE-VLA, respectively.
With $\pi_{0.5}$, the corresponding success rates rise from 11.2\% to 26.0\% and 51.2\%.
At five cameras, EE-VLA approaches conventional full multi-view processing with GR00T N1.7 (35.6\% vs.\ 37.2\%) and outperforms it with $\pi_{0.5}$ (51.2\% vs.\ 42.4\%).

\jetsonLatencyMain
\efficiencyMain

\subsection{Computational Efficiency and Scalability}
\label{sec:exp:efficiency}

In this section, we quantify the computational cost of additional cameras and measure its impact on inference.

\noindent\textbf{Training and Inference Compute.}
As analyzed in \Cref{sec:scalability}, EE-VLA reduces the computational overhead of additional views by avoiding their processing in the large VLM.
As shown in \Cref{tab:robocasa-gr1-training-time}, scaling GR00T N1.7 from one to five cameras increases training FLOPs by only 77\% with EE-VLA, compared with 240\% for conventional multi-view processing.
The computational savings extend to $\pi_{0.5}$, where EE-VLA reduces five-camera training FLOPs from 707.3 to 225.7 EFLOPs.
EE-VLA also reduces training costs from 205 to 159 GPU-hours for GR00T N1.7 and from 1,186 to 895 GPU-hours for $\pi_{0.5}$.
A similar trend holds for inference, where FLOPs increase by only 25.0\% with EE-VLA, compared with 214.5\% for conventional processing when scaling GR00T N1.7 from one to five cameras.

\noindent\textbf{On-Device Inference Latency.}
To examine whether these computational savings translate into practical inference speedups, we measure latency across camera counts and image resolutions on NVIDIA Jetson AGX Orin and Thor (\Cref{fig:latency-groot}).
The latency advantage of EE-VLA becomes more pronounced with additional cameras and higher image resolutions.
With edge experts running concurrently on the Jetson device, EE-VLA reduces GR00T N1.7 latency from 961 to 368\,ms on Orin and from 441 to 185\,ms on Thor at $640\times640$ resolution with five cameras, corresponding to $2.61\times$ and $2.38\times$ speedups over conventional multi-view processing, respectively.

\noindent\textbf{Offboard Edge Experts.}
Beyond concurrent on-device execution, EE-VLA also supports offboard deployment, as its edge experts operate independently of the central VLM.
By offloading edge experts to peripheral devices, central-board execution time is reduced to 284\,ms on Orin and 142\,ms on Thor under the same five-camera, $640\times640$ setting.
Additional results across resolutions, camera counts, and VLA architectures are provided in \Cref{app:sec:jetson_latency}.

\noindent\textbf{Comparison with Efficient VLA Methods.}
To further assess EE-VLA's computational efficiency, we compare it with existing efficient VLA methods that reduce inference costs through visual token pruning, caching, or their combination.
These include ADP~\citep{pei2026adp}, VLA-Pruner~\citep{liu2025vlapruner}, VLA-Cache~\citep{xu2025vlacache}, and EfficientVLA~\citep{yang2025efficientvla}.
As shown in \Cref{fig:eff_methods}, EE-VLA achieves a favorable success--efficiency trade-off, maintaining competitive manipulation performance with substantially lower inference FLOPs and on-device latency.

% \robocasaBlackoutTableMain
\robocasaBlackoutTableSuppHere % S8

\policyLearningMain

\newcommand{\viewOcclusionMain}{%
\begin{wrapfigure}{r}{\cvprcolumnwidth}
    \centering
    \includegraphics[width=\linewidth]{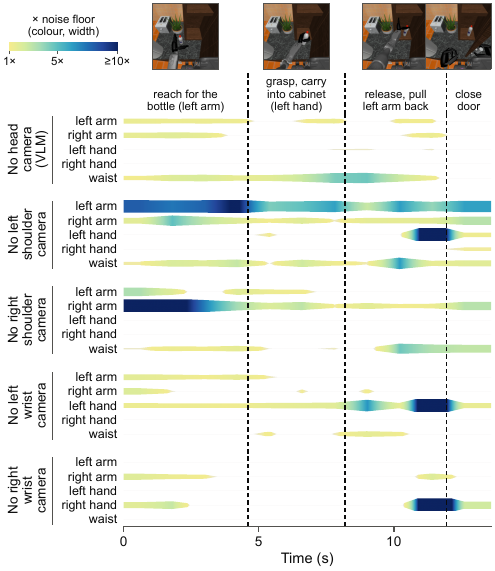}
    \caption{
        \textbf{Camera-wise action sensitivity.}
        Action deviations when individual camera views are masked.
        Ribbon color and width indicate deviations relative to the noise floor, defined as action variation caused by changing only the flow-matching sampling noise.
        Ratios at or below $1\times$ are omitted.
        Detailed analysis protocol and camera frames are provided in \Cref{app:sec:occlusion_analysis}.
    }
    \label{fig:view-occlusion}
\end{wrapfigure}
}

\newcommand{\viewOcclusionSuppBody}[1]{%
  \centering
  \includegraphics[width=\textwidth]{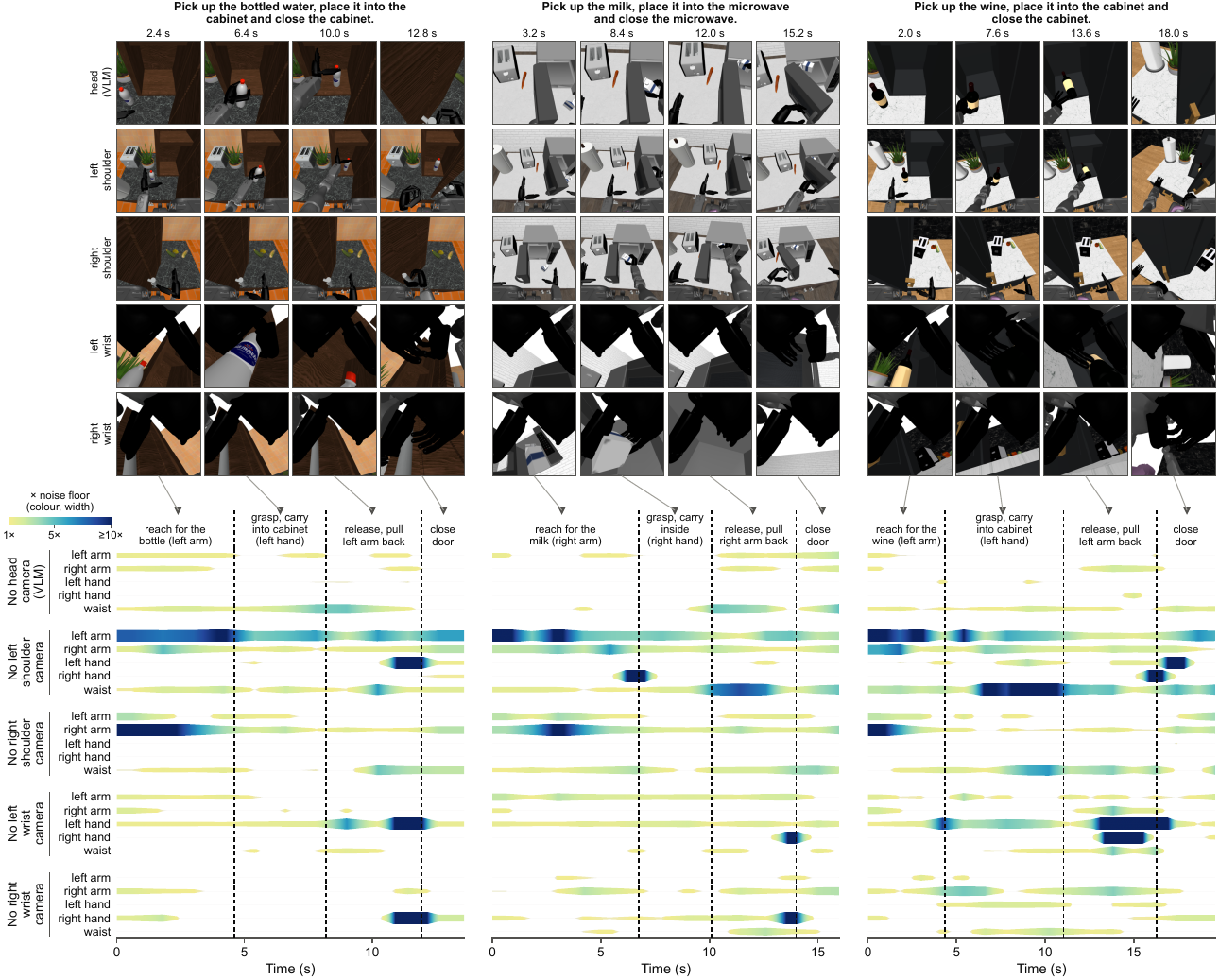}
#1{\textbf{Camera-wise action sensitivity across three manipulation tasks.}
We analyze successful episodes of \texttt{PnPBottleToCabinetClose} (13.6\,s), \texttt{PnPMilkToMicrowaveClose} (16.0\,s), and \texttt{PnPWineToCabinetClose} (19.6\,s), with the first also presented in the main paper. The top panels show camera observations at representative manipulation phases, with dashed lines indicating phase boundaries identified from the recorded robot commands. Ribbon color and width indicate action deviations caused by masking individual camera views relative to the flow-matching sampling-noise floor, with ratios at or below $1\times$ omitted. Across the three tasks, shoulder-view masking predominantly affects the corresponding arm actions, while wrist-view masking induces pronounced deviations in the corresponding hand actions, particularly during later manipulation stages.}

  \label{fig:view-occlusion-frames}
}
\newcommand{\viewOcclusionSupp}{%
\begin{figure*}[t]
\viewOcclusionSuppBody{\caption}
\end{figure*}
}
\newcommand{\viewOcclusionSuppHere}{%
\par\medskip
{\viewOcclusionSuppBody{\captionof{figure}}\par}
\medskip
}

\subsection{Benefits of Multi-View Perception}
\label{sec:exp:multiview_benefits}

We further examine whether complementary views improve robustness and learning efficiency, and how individual cameras affect action predictions.

\viewOcclusionMain
\noindent\textbf{Robustness to Observation Loss.}
In real-world robotic deployments, camera observations may be disrupted by factors such as sensor faults or communication failures.
To assess whether complementary viewpoints can mitigate such observation loss, we introduce intermittent blackouts of the head-view camera, which serves as the sole camera input to the VLM in EE-VLA, during RoboCasa-GR1-Tabletop-Tasks evaluation.
As shown in \Cref{tab:robocasa-gr1-blackout-success}, the single-view baseline achieves 36.5\% success, compared with 51.2\% in the clean setting in \Cref{tab:robocasa-gr1-success}.
With additional cameras, both conventional processing and EE-VLA achieve higher success rates, reaching 66.1\% and 64.2\% with five cameras, respectively.
These results suggest that complementary viewpoints help mitigate observation loss, with EE-VLA retaining benefits comparable to conventional processing.

\noindent\textbf{Policy Learning Efficiency.}
We investigate how additional viewpoints improve demonstration data efficiency and training-step efficiency on RoboCasa-GR1-Tabletop-Tasks.
As shown in \Cref{fig:policy-learning} (a), five-camera EE-VLA achieves over 40\% success with only 60 demonstrations per task, whereas the single-camera baseline requires 250 demonstrations per task among the evaluated budgets.
Similarly, \Cref{fig:policy-learning} (b)--(d) shows faster learning with additional views: five-camera EE-VLA reaches 40\% success in 31k steps and a training loss of 0.0185 in 28k steps, compared with 47k and 44k steps for the single-camera baseline, respectively.

\noindent\textbf{Camera-Wise Action Sensitivity.}
To examine how individual viewpoints influence action prediction, we analyze a successful \textit{PnPBottleToCabinetClose} episode using five-camera EE-VLA built on GR00T N1.7.
We replay the recorded observations in an open-loop setting, masking one camera view at a time while keeping all other inputs and the flow-matching sampling noise fixed.
For each masked view, we measure the deviation from the unmasked action predictions across different action components.
To distinguish masking-induced deviations from the inherent variability of flow-matching sampling, we normalize these deviations by a noise floor estimated by varying only the sampling noise while retaining all camera observations.

As shown in \Cref{fig:view-occlusion}, the effects of masking differ across camera viewpoints, action components, and manipulation phases.
Masking the left and right shoulder views predominantly affects the corresponding arm actions, with these effects persisting during arm movements.
In contrast, masking the wrist views induces pronounced deviations in the corresponding hand actions, particularly during later manipulation stages involving object release and interaction with the cabinet.
Head-view masking is particularly associated with deviations in waist actions.
Similar shoulder- and wrist-view sensitivity patterns are observed in successful episodes of two additional manipulation tasks, as shown in \Cref{app:sec:occlusion_analysis}.
Notably, these view-, action-, and phase-dependent sensitivity patterns emerge despite each additional camera being represented by a single compact visual token, suggesting that lightweight visual experts provide action-relevant visual conditioning throughout manipulation.

\section{Conclusion}
We presented Edge-Expert VLA (EE-VLA), an efficient framework for multi-view integration that processes additional camera observations through lightweight visual experts and compact action-side conditioning, bypassing the large VLM.
Across three manipulation benchmarks and two VLA architectures, EE-VLA achieves comparable or improved performance with substantially lower training and inference costs.
These results highlight EE-VLA as an efficient and scalable approach to multi-view robotic manipulation.

\bibliographystyle{assets/plainnat}
\bibliography{main}

%%%%%%%%% SUPPLEMENTARY MATERIAL
\clearpage
\appendix
% Supplementary title
\begin{center}
    {\LARGE\sffamily\bfseries\thetitle\par}
    \vspace{0.5em}
    {\Large\sffamily\bfseries Supplementary Material\par}
\end{center}

\vspace{0.75em}

% Supplementary table and figure numbering
\setcounter{table}{0}
\setcounter{figure}{0}
\renewcommand{\thetable}{S\arabic{table}}
\renewcommand{\thefigure}{S\arabic{figure}}

% Unique hyperref anchors
\renewcommand{\theHsection}{supp.\Alph{section}}
\renewcommand{\theHtable}{supp.\arabic{table}}
\renewcommand{\theHfigure}{supp.\arabic{figure}}

\section{Training and Inference Costs}
\trainingTimeSuppHere
Training costs in GPU-hours are measured using the average training step time, total training steps, and number of GPUs. Training FLOPs represent the cumulative forward and backward computation over all training steps, independent of the underlying hardware. GR00T N1.7~\citep{gr00tn1_2025} is trained for 60k steps on 16 NVIDIA GB300 GPUs, while $\pi_{0.5}$~\citep{black2025pi05} is trained for 70k steps on 64 NVIDIA H100 GPUs, both with a batch size of 512. Inference FLOPs and latency are measured for generating an action chunk, following each VLA model's original inference configuration: 4 denoising steps for GR00T N1.7 and 10 for $\pi_{0.5}$. Inference latency is evaluated on Jetson AGX Thor at batch size 1 and $256\times256$ resolution per camera. For EE-VLA, the visual experts run concurrently with the host VLM on the same device.

% \newpage
\section{RoboCasa-GR1-Tabletop-Tasks Benchmark}
\robocasaCamerasSuppHere

\section{Colosseum V2 Benchmark}
\colosseumCamerasSuppHere

\section{Out-of-Sight Manipulation Benchmark (OoS-Bench)}
\label{sec:oos_bench}

\paragraph{Benchmark Motivation and Design.}
While existing robotic manipulation benchmarks provide a broad range of tasks for evaluating manipulation capabilities, they do not explicitly target scenarios in which task-relevant visual information is occluded or outside the field of view of a primary camera. Consequently, improvements from multi-view perception can be difficult to isolate from other factors affecting manipulation performance. To more directly assess the benefits of complementary viewpoints, we introduce the Out-of-Sight Manipulation Benchmark (OoS-Bench), comprising five tasks built within the RoboCasa-GR1 tabletop environment (\Cref{fig:OoS-Bench}).

Each task is designed around an event that occurs at a random time during the episode and determines the appropriate action to be taken by the robot. Critically, the event or its associated task-relevant information may be occluded or outside the field of view of the head camera. This design allows us to evaluate whether a policy can leverage complementary visual observations to identify and respond to task-relevant events during manipulation.

\paragraph{Task Descriptions.}
\begin{itemize}
    \item \textbf{Stop Rolling Can / Ball} 
    (\textit{``stop the rolling can / ball''}).
    A can or ball rolls toward the robot along one of several possible trajectories, including frontal, diagonal, and lateral approaches near the edge of the table. The robot must intercept the moving object with its hand to prevent it from rolling off the table. Objects approaching from the sides may not be visible from the head camera. An episode is successful if the object is brought to a stop on the table and fails if the robot moves its hand before the object begins rolling.

    \item \textbf{Pop Drawer} 
    (\textit{``push the drawer that pops open back in''}).
    A box contains three drawers beneath a hood that obstructs the head camera's view of the drawers. At a random time during the episode, one of the drawers pops open, and the robot must identify and close it. Success requires closing the opened drawer within the allotted time without first interacting with another drawer.

    \item \textbf{Light-Up Button} 
    (\textit{``press the button that lights up''}).
    Three gray buttons are mounted on the same box beneath the hood, which occludes them from the head camera's view. At a random time during the episode, one of the buttons lights up, and the robot must identify and press it. Success requires pressing the illuminated button within the allotted time, while premature or incorrect button presses result in failure.

    \item \textbf{Drop Block} 
    (\textit{``take the block out of the cabinet''}).
    The cabinet door is held open by the robot's left hand, obstructing the head camera's view of the cabinet interior. The cabinet is initially empty, and at a random time during the episode, a block drops into one of three compartments inside the cabinet. The robot must locate and retrieve the block with its right hand and place it on the table while keeping the door open. Success requires placing the block on the table within the allotted time while keeping the cabinet door open.
\end{itemize}

\paragraph{Camera Configurations.}
All cameras are mounted on the robot. For each task, we consider three camera configurations: a single-camera configuration using only the head camera, a three-camera configuration incorporating two additional task-specific viewpoints, and a five-camera configuration incorporating two further viewpoints. The configurations are nested, allowing us to examine the effect of progressively increasing visual coverage.

\paragraph{Training Data and Evaluation Protocol.}
For each task, we generate demonstrations using a scripted policy and collect 500 successful demonstrations for training. Each demonstration records RGB observations from all cameras at a resolution of $256 \times 256$ and a frequency of 20~Hz, together with the GR1 robot's joint states and actions. Recording all camera observations allows us to train policies under different camera configurations using the same underlying demonstrations, ensuring that comparisons are not confounded by differences in demonstration data. We evaluate each policy over 100 episodes per task, using an identical set of evaluation seeds across models and camera configurations.
\multiviewGrCamerasSuppHere

\section{Jetson Latency Data}
\label{app:sec:jetson_latency}
\jetsonLatencySuppHere

\section{Comparison with Existing Efficient VLA Methods}
\efficiencySuppHere

We compare EE-VLA with four existing efficient VLA methods: ADP \citep{pei2026adp}, VLA-Cache \citep{xu2025vlacache}, VLA-Pruner \citep{liu2025vlapruner}, and EfficientVLA \citep{yang2025efficientvla}. Each method is applied to the GR00T N1.7 model trained with conventional multi-view processing for the corresponding camera configuration. For ADP, VLA-Cache, and VLA-Pruner, we use their official implementations. For EfficientVLA, we implement visual token pruning and action-head caching, as no official implementation is available. Specifically, we retain 50\% of the visual tokens based on attention relevance and feature diversity after the second LLM layer, and reuse intermediate action-head computations at alternating denoising steps. We exclude LLM layer skipping, as skipping four of the 12 LLM layers reduced success rates to 4--11\% in our experiments.

\newpage
\section{Camera-Wise Action Sensitivity}
\label{app:sec:occlusion_analysis}
\viewOcclusionSuppHere

We analyze camera-wise action sensitivity using EE-VLA built on GR00T N1.7 with five cameras: one head view processed by the VLM and four additional wrist and shoulder views processed by lightweight visual experts. We examine three successful manipulation episodes: \texttt{PnPBottleToCabinetClose} (13.6\,s), \texttt{PnPMilkToMicrowaveClose} (16.0\,s), and \texttt{PnPWineToCabinetClose} (19.6\,s). The first episode is also presented in the main paper. During closed-loop evaluation, we record the observations, proprioceptive states, language instructions, and predicted action chunks at each policy decision. We then replay the recorded observations in an open-loop setting, masking one camera view at a time while keeping all other inputs and the flow-matching sampling noise fixed.

For each masked camera view $c$ and action group $g$, we compute the root-mean-square (RMS) deviation between the masked and unmasked action predictions over the action prediction horizon $H=8$:
\begin{equation}
D_{c,g} = \sqrt{\frac{1}{H|g|}\sum_{h=1}^{H}\sum_{j\in g}\left(a_{h,j}^{(c)}-a_{h,j}^{\mathrm{full}}\right)^2},
\end{equation}
where $a_{h,j}^{(c)}$ and $a_{h,j}^{\mathrm{full}}$ denote the predicted action component $j$ at horizon step $h$ with camera view $c$ masked and with all views available, respectively, and $|g|$ is the number of action dimensions in group $g$. To account for sampling variability, we separately estimate a noise floor by changing only the flow-matching noise seed while keeping all observations unchanged. We divide each episode into 1.2-second windows and report the ratio of the median masking-induced RMS deviation to the median noise-floor RMS deviation within each window, excluding the first policy decision due to unusually high sampling variability. In \Cref{fig:view-occlusion-frames}, ribbon color and width represent this ratio, with values at or below $1\times$ omitted. Manipulation phases are identified from the recorded hand commands, and representative camera observations are shown for each phase.

Across the three tasks, masking individual camera views produces distinct patterns of action deviations across action components and manipulation phases. Masking the left and right shoulder views predominantly affects the corresponding arm actions, with these effects persisting during arm movements. In contrast, wrist-view masking induces pronounced deviations in the corresponding hand actions, particularly during later manipulation stages involving object release and interaction. Head-view masking also produces substantial deviations in waist actions, although its effects extend to other action components. These results reveal view-, action-, and phase-dependent patterns of sensitivity, suggesting that complementary viewpoints influence action prediction in distinct ways rather than contributing uniformly across action components. Notably, these effects emerge despite each additional camera being represented by a single compact token, suggesting that EE-VLA can provide distinct, action-relevant visual conditioning through lightweight visual experts.

%%%%%%%%%%%%%%%%%%%%%%%%%%%%%%%%%
% O-Complexity Analysis
%%%%%%%%%%%%%%%%%%%%%%%%%%%%%%%%%

\section{Detailed Computational Complexity Analysis}
\label{app:complexity}

We analyze the incremental inference computation required to incorporate additional camera views into GR00T N1.7 and $\pi_{0.5}$. Our analysis follows the computational paths of the corresponding implementations and distinguishes three sources of overhead: 1) visual encoding, 2) VLM backbone processing, and 3) action generation. We focus on the dominant matrix multiplications in Transformer layers, including projections, attention, and feed-forward networks (FFNs). Unless otherwise specified, we consider batch size one and omit lower-order operations such as normalization, activation functions, and positional encoding. Implementation-specific costs and attention-mask behavior are discussed separately.

\subsection{Notation and Analysis Scope}

\begin{table}[H]
\centering
\caption{\textbf{Architecture parameters used in the complexity analysis.} SA and CA denote self-attention and cross-attention, respectively.}
\label{tab:complexity_parameters}
\footnotesize
\setlength{\tabcolsep}{4pt}
\renewcommand{\arraystretch}{1.0}
\begin{tabular}{@{}lcc@{}}
\toprule
Parameter & GR00T N1.7 & $\pi_{0.5}$ \\
\midrule
Host visual encoder
& Qwen3-VL ViT & SigLIP So400m/14 \\
VLM tokens/view ($T_v$)
& 66 & 256 \\
Lightweight expert
& \multicolumn{2}{c}{DINOv3 ViT-B/16} \\
Expert tokens/depth/dim.
& \multicolumn{2}{c}{$261$ / $12$ / $768$} \\
Edge tokens/view
& \multicolumn{2}{c}{$1$} \\
Action architecture
& DiT & MoT \\
Action tokens
& $Q=41$ & $A=50$ \\
Action layers
& $16$ SA + $16$ CA & $18$ \\
Image/text CA blocks
& $8$ / $8$ & -- \\
Action hidden dim. ($d_a$)
& 1536 & 1024 \\
Context dim. ($d_c$)
& 2048 & -- \\
Flow steps ($R$)
& 4 & 10 \\
Context K/V cache
& No & VLM prefix \\
EE integration
& CA context & Full suffix \\
\bottomrule
\end{tabular}
\end{table}

Consider a host VLA with its original camera configuration. We introduce $K$ additional camera views and compare conventional multi-view processing with EE-VLA. Conventional processing routes the additional images through the host visual encoder and VLM, whereas EE-VLA processes them using lightweight visual experts and integrates their representations directly into action generation.
Let $T_v$ denote the number of VLM sequence tokens introduced by each additional camera in conventional processing. The total number of additional tokens is
\begin{equation}
B=T_vK.
\label{eq:app_added_tokens}
\end{equation}
For the analyzed configurations with $256 \times 256$ input resolution, $T_v=66$ in GR00T N1.7 and $T_v=256$ in $\pi_{0.5}$. In GR00T N1.7, the 66 tokens comprise 64 image tokens and two visual delimiters. EE-VLA instead introduces one compact action-side token per additional camera.

We denote the original VLM sequence length by $L$ and the number of flow-matching inference steps by $R$. Transformer depth, hidden dimension, and FFN intermediate dimension are denoted by $n$, $d$, and $f$, with subscripts identifying the corresponding module.
For cross-attention-based action generation, $Q$ denotes the number of action-side query tokens, $n_c$ the number of cross-attention layers executing computation, $d_c$ the conditioning-context dimension, and $d_a$ the action hidden dimension. For MoT-based action generation, $A$ denotes the original action-expert suffix length and $n_a$ the number of action-expert Transformer layers.
Throughout this section, incremental complexity refers to the additional computation relative to the original camera configuration. The original visual-language pathway and action-generation computation shared by both configurations are excluded.

\subsection{Incremental Computation in Visual Encoding}

Both conventional processing and EE-VLA must encode the additional camera observations. However, they differ in the computational cost of visual encoding, the additional processing required in the VLM backbone, and the overhead introduced in downstream action generation. Conventional processing routes additional views through the host visual encoder and VLM backbone, introducing numerous visual tokens that also increase action-side computation. In contrast, EE-VLA uses lightweight visual experts to encode additional views into compact tokens that bypass the VLM backbone and directly condition action generation.

Consider a Vision Transformer (ViT) with $N$ internal tokens, $n$ Transformer layers, hidden dimension $d$, and FFN intermediate dimension $f$. The dominant computations in each layer are token-wise projections and FFNs, which scale as $\mathcal{O}(N(d^2+df))$, and self-attention, which scales as $\mathcal{O}(N^2d)$. The per-image encoding complexity is therefore
\begin{equation}
\mathcal{C}_{\mathrm{ViT}}
=
\mathcal{O}\left(
n\left[N(d^2+df)+N^2d\right]
\right).
\label{eq:app_vit_complexity}
\end{equation}
When $f=\Theta(d)$, this simplifies to
\begin{equation}
\mathcal{C}_{\mathrm{ViT}}
=
\mathcal{O}\left(
n[Nd^2+N^2d]
\right).
\end{equation}
These expressions exclude patch embedding and architecture-specific operations, which are included when computing implementation-level FLOPs.

The above complexity characterizes the dominant computational cost of processing an image through a ViT-based visual encoder. In our comparison, the host visual pathway and lightweight expert pathway differ in their encoder architectures and associated computational costs. We denote their per-camera costs, including feature projections, by $F_H$ and $F_E$, respectively. The incremental visual processing costs for $K$ additional cameras are then
\begin{equation}
\begin{aligned}
\Delta\mathcal{C}_{\mathrm{vis}}^{\mathrm{conv}}
&=\mathcal{O}(KF_H),\\
\Delta\mathcal{C}_{\mathrm{vis}}^{\mathrm{EE}}
&=\mathcal{O}(KF_E).
\end{aligned}
\label{eq:app_visual_cost}
\end{equation}
EE-VLA employs DINOv3 ViT-B/16 \citep{simeoni2025dinov3} as its visual expert, with 12 Transformer layers and a hidden dimension of 768. Each image produces 256 patch tokens, one \texttt{[CLS]} token, and four register tokens, yielding 261 internal tokens. Although EE-VLA retains only the \texttt{[CLS]} representation for downstream integration, the visual expert still processes the complete internal token sequence. Thus, the encoding cost is determined by the full visual expert rather than by the number of retained output tokens. The retained representation is projected to the action-side feature dimension through a two-layer MLP with LayerNorm. Since this projection operates on a single token per view, its computational cost is small relative to the ViT encoding cost and is included in $F_E$. The advantage of EE-VLA is twofold: the lightweight expert has a substantially smaller per-image computational cost than the corresponding host visual encoder ($F_E \ll F_H$ in our configurations), and only one compact representation per view is propagated to action generation.

\subsection{Incremental Computation in the VLM Backbone}

In conventional multi-view processing, additional camera observations increase the VLM sequence length from $L$ to $L+B$ (\Cref{eq:app_added_tokens}). We derive the resulting computation increase for a dense self-attention Transformer.
For a layer with hidden dimension $d_v$ and FFN intermediate dimension $f_v$, token-wise projections and FFNs require
\begin{equation}
\mathcal{C}_{\mathrm{token}}(L)
=
\mathcal{O}\left(
L(d_v^2+d_vf_v)
\right).
\end{equation}
Introducing $B$ additional tokens increases this component by
\begin{equation}
\Delta\mathcal{C}_{\mathrm{token}}
=
\mathcal{O}\left(
B(d_v^2+d_vf_v)
\right).
\label{eq:app_token_increment}
\end{equation}
The attention score matrix expands from $L\times L$ to $(L+B)\times(L+B)$. The additional query-key interactions are
\begin{equation}
\begin{aligned}
(L+B)^2-L^2
&=2LB+B^2.
\end{aligned}
\end{equation}
Since attention-score computation and weighted-value aggregation scale linearly with the attention hidden dimension, their incremental cost is
\begin{equation}
\Delta\mathcal{C}_{\mathrm{attn}}
=
\mathcal{O}\left(
(2LB+B^2)d_v
\right).
\label{eq:app_attention_increment}
\end{equation}
Combining the token-wise and attention components across $n_v$ Transformer layers, we define the leading-order incremental VLM workload as
\begin{equation}
\mathcal{V}(B)
=
n_v\left[
B(d_v^2+d_vf_v)
+
(2LB+B^2)d_v
\right].
\label{eq:app_vlm_complexity}
\end{equation}
The corresponding computational complexity is $\mathcal{O}(\mathcal{V}(B))$. This expression suppresses constant factors associated with attention projections, grouped-query attention, and FFN architecture. It represents the principal Transformer computation rather than an exact FLOPs count.

In contrast, EE-VLA processes the additional camera representations outside the VLM. The original VLM sequence length remains $L$, giving
\begin{equation}
\Delta\mathcal{C}_{\mathrm{VLM}}^{\mathrm{EE}}=0.
\label{eq:app_zero_vlm}
\end{equation}
This analysis considers only the incremental computation introduced by additional cameras; the host VLM continues to process its original inputs through the existing vision--language pathway.

\subsection{Incremental Computation in Action Generation: Cross-Attention (GR00T N1.7)}

GR00T N1.7 \citep{gr00tn1_2025} employs a separate DiT action-generation module conditioned on VLM representations. Additional camera views increase the conditioning-memory length but do not change the number of action-side query tokens.

Let $Q$ be the number of action queries, $d_c$ the conditioning-context dimension, and $d_a$ the action hidden dimension. For each additional conditioning token, the key/value projections incur computation proportional to $d_cd_a$. Attention-score computation and weighted-value aggregation between $Q$ queries and one additional key/value token incur computation proportional to $Qd_a$.
Therefore, adding $B$ conventional visual tokens increases the computation of one cross-attention block by
\begin{equation}
\Delta\mathcal{C}_{\mathrm{CA}}^{\mathrm{conv}}
=
\mathcal{O}\left(
B[d_cd_a+Qd_a]
\right).
\label{eq:app_gr_layer}
\end{equation}
In GR00T N1.7 (GR), the conditioning key/value projections are recomputed at each flow-matching step rather than cached across steps. With $n_c$ cross-attention blocks and $R$ inference steps, the incremental action-generation complexity for conventional multi-view processing is
\begin{equation}
\Delta\mathcal{C}_{\mathrm{act,GR}}^{\mathrm{conv}}
=
\mathcal{O}\left(
Rn_cBd_a(d_c+Q)
\right).
\label{eq:app_gr_conv}
\end{equation}
EE-VLA introduces one compact conditioning token per additional camera. Consequently, the number of added memory tokens decreases from $B=T_vK$ to $K$, yielding
\begin{equation}
\Delta\mathcal{C}_{\mathrm{act,GR}}^{\mathrm{EE}}
=
\mathcal{O}\left(
Rn_cKd_a(d_c+Q)
\right).
\label{eq:app_gr_ee}
\end{equation}
Defining $\alpha=d_a(d_c+Q)$, these expressions become
\begin{equation}
\begin{aligned}
\Delta\mathcal{C}_{\mathrm{act,GR}}^{\mathrm{conv}}
&=\mathcal{O}(Rn_cK T_v\alpha),\\
\Delta\mathcal{C}_{\mathrm{act,GR}}^{\mathrm{EE}}
&=\mathcal{O}(Rn_cK\alpha).
\end{aligned}
\label{eq:app_gr_comparison}
\end{equation}
The two methods incur the same types of incremental cross-attention operations, but process different numbers of additional conditioning tokens. Hence, their leading-order incremental action-side workloads differ by the token-count factor $T_v=B/K$, when the same cross-attention implementation is used. This factor represents the reduction in incremental action-side computation due to additional cameras, rather than the speedup of the entire action-generation module.

\paragraph{Image- and text-conditioned cross-attention.}
The GR00T N1.7 action module contains 32 alternating attention blocks: 16 self-attention blocks and 16 cross-attention blocks. Of the 16 cross-attention blocks, eight are image-conditioned and eight are text-conditioned. Additional edge tokens are assigned to the image modality. Accordingly, they are directly attended to by the eight image-conditioned blocks, whereas their contributions are masked in the eight text-conditioned blocks. However, our GR00T N1.7 implementation computes key/value projections and dense attention scores over the complete conditioning sequence in all 16 cross-attention blocks before applying modality-specific masks. Thus, although only eight blocks directly use the additional edge tokens, all 16 blocks incur computation involving these tokens. For this reason, the implementation-level complexity analysis uses $n_c=16$, rather than eight. An optimized implementation that avoids processing masked edge tokens in text-conditioned blocks could reduce this overhead, but such an optimization is not included in our implementation.

\subsection{Incremental Computation in Action Generation: Mixture-of-Transformers ($\pi_{0.5}$)}

Unlike GR00T, $\pi_{0.5}$ \citep{black2025pi05} uses a Mixture-of-Transformers (MoT) architecture comprising a VLM prefix and an action-expert suffix. The two pathways have distinct Transformer parameters but interact through layer-wise attention.

Let $L$ denote the original VLM prefix length and $A$ the number of action-expert suffix tokens. During inference, the VLM prefix is computed once, and its layer-wise key/value states are cached. The action expert then executes for $R$ flow-matching steps, attending to the cached VLM prefix and its own suffix tokens.

\paragraph{Conventional multi-view processing.}
In conventional processing, each additional camera contributes $T_v$ visual tokens to the VLM prefix. For $K$ cameras, the prefix length increases from $L$ to $L+B$, where $B=T_vK$, while the action-expert suffix length remains $A$.
The original action expert performs attention with $A$ suffix queries over $L+A$ keys. With the additional prefix tokens, the key length increases to $L+B+A$. The increase in attention interactions is therefore
\begin{equation}
\begin{aligned}
A(L+B+A)-A(L+A)
&=AB.
\end{aligned}
\label{eq:app_mot_conv_attn}
\end{equation}
Because the action-expert query count remains unchanged, there are no additional suffix-token projections or FFN computations. Furthermore, the additional prefix tokens are processed by the VLM pathway, and their key/value states are cached rather than recomputed during each denoising step.
Consequently, with $n_a$ action-expert layers and hidden dimension $d_a$, the incremental action-generation complexity is
\begin{equation}
\Delta\mathcal{C}_{\mathrm{act,MoT}}^{\mathrm{conv}}
=
\mathcal{O}(Rn_aABd_a).
\label{eq:app_mot_conv}
\end{equation}

\paragraph{EE-VLA suffix-token integration.}
EE-VLA keeps the original VLM prefix unchanged and introduces one compact edge token per additional camera into the action-expert suffix. The suffix length therefore increases from $A$ to $A+K$.
In the analyzed implementation, the edge tokens are full action-expert suffix tokens rather than key/value-only memory. They undergo query, key, and value projections, attention, output projections, and FFN computation in every action-expert layer during each denoising step.
Assuming that the FFN intermediate dimension is proportional to $d_a$, the additional token-wise projection and FFN cost per layer is
\begin{equation}
\Delta\mathcal{C}_{\mathrm{token}}^{\mathrm{EE}}
=
\mathcal{O}(Kd_a^2).
\label{eq:app_mot_ee_token}
\end{equation}
The corresponding dense suffix attention matrix has $(A+K)$ query rows and $(L+A+K)$ key columns. Relative to the original action expert, the increase in attention interactions is
\begin{equation}
\begin{aligned}
&(A+K)(L+A+K)-A(L+A)\\
&\qquad=KL+2AK+K^2\\
&\qquad=K(L+2A+K).
\end{aligned}
\label{eq:app_mot_attention}
\end{equation}
The three components of this increase are:
\begin{itemize}
    \item $KL$: additional edge queries attending to the VLM prefix
    \item $2AK$: interactions between edge tokens and action tokens in the dense attention matrix
    \item $K^2$: interactions among edge tokens.
\end{itemize}
% The implemented attention mask suppresses some of these interactions, as discussed below. Nevertheless, the dense attention kernel performs the corresponding matrix multiplications before masking, so these entries remain part of the measured matrix-multiplication workload.
Although the attention mask prevents certain token interactions (\Cref{app:complex:attention_mask}), our $\pi_{0.5}$ implementation uses dense attention without skipping the corresponding matrix multiplications. Therefore, these masked interactions are included in the attention FLOPs.
Combining token-wise and attention costs over $n_a$ layers and $R$ denoising steps gives
\begin{equation}
\Delta\mathcal{C}_{\mathrm{act,MoT}}^{\mathrm{EE}}
=
\mathcal{O}\left(
Rn_aK[d_a^2+(L+2A+K)d_a]
\right).
\label{eq:app_mot_ee}
\end{equation}

\paragraph{Comparison of incremental action-side costs.}
Substituting $B=T_vK$ into \Cref{eq:app_mot_conv} and factoring out the common terms in \Cref{eq:app_mot_ee}, we obtain
\begin{equation}
\begin{aligned}
\Delta\mathcal{C}_{\mathrm{act,MoT}}^{\mathrm{conv}}
&= \mathcal{O}\left(Rn_aKd_a[T_vA]\right),\\
\Delta\mathcal{C}_{\mathrm{act,MoT}}^{\mathrm{EE}}
&= \mathcal{O}\left(Rn_aKd_a[d_a+L+2A+K]\right).
\end{aligned}
\label{eq:app_mot_comparison}
\end{equation}
Both expressions share the factor $Rn_aKd_a$, but differ in the remaining terms. Conventional multi-view processing incurs attention overhead proportional to $T_vA$, reflecting the interaction between action tokens and the numerous visual tokens introduced by each additional camera. In contrast, EE-VLA replaces these visual tokens with a single compact token per camera, avoiding the dependence on $T_v$ at the action-generation stage while incurring additional token processing and attention costs. For the considered $\pi_{0.5}$ configuration, where $T_vA$ is large relative to $d_a+L+2A+K$, this compact integration offers a favorable trade-off between additional token processing and attention overhead.

\subsection{Attention Masks and Actual Computation}
\label{app:complex:attention_mask}
The computational complexity of masked attention depends on whether the implementation skips masked query-key interactions or computes dense attention before masking.
In the analyzed $\pi_{0.5}$ EE-VLA implementation, the action-expert suffix consists of edge tokens followed by action tokens. The attention mask allows edge queries to attend to the VLM prefix and edge tokens, while action queries attend to the VLM prefix, edge tokens, and action tokens. The original VLM prefix does not attend to the suffix.
Therefore, the functional attention pattern is not fully bidirectional across the entire suffix: edge queries cannot attend to action tokens. However, the analyzed implementation uses dense attention computation and subsequently applies the attention mask. Consequently, the computational workload follows the full $(A+K)\times(L+A+K)$ score matrix used in \Cref{eq:app_mot_attention}, including entries that do not contribute to the attention output.
A specialized sparse or block-wise attention implementation could avoid some masked computations and reduce the corresponding FLOPs. Such an optimization is not assumed in the present analysis.

\subsection{Computation Distribution and Offloading}

The lightweight visual experts process additional camera observations independently of the host VLM and action-generation module, enabling flexible computation placement. EE-VLA supports concurrent onboard execution, with the option to offload visual processing to peripheral devices near the cameras.

In onboard execution, the visual experts and feature projection operate on the central processor, potentially concurrently with the original vision--language pathway. The incremental central computation is
\begin{equation}
\Delta\mathcal{C}_{\mathrm{central}}^{\mathrm{onboard}}
=
\Delta\mathcal{C}_{\mathrm{vis}}^{\mathrm{EE}}
+
\Delta\mathcal{C}_{\mathrm{act}}^{\mathrm{EE}},
\label{eq:app_central_cost}
\end{equation}
where $\Delta\mathcal{C}_{\mathrm{vis}}^{\mathrm{EE}}=\mathcal{O}(KF_E)$ includes both visual expert encoding and feature projection, as defined in \Cref{eq:app_visual_cost}.

When visual processing is offloaded, the lightweight visual experts execute on peripheral processors and transmit one compact representation per additional camera to the central processor. Feature projection may be performed either on the peripheral processors before transmission or on the central processor after transmission. Since its computational cost is small relative to visual expert encoding, the dominant incremental central computation is
\begin{equation}
\Delta\mathcal{C}_{\mathrm{central}}^{\mathrm{off}}
\approx
\Delta\mathcal{C}_{\mathrm{act}}^{\mathrm{EE}}.
\label{eq:app_offload_cost}
\end{equation}

Let $d_{\mathrm{tx}}$ denote the dimension of the transmitted representation and $b$ the number of bits per feature element. The total feature payload for $K$ additional cameras is
\begin{equation}
\mathcal{D}_{\mathrm{EE}}=Kd_{\mathrm{tx}}b.
\label{eq:app_offload_payload}
\end{equation}
The transmitted dimension depends on whether feature projection is performed before or after transmission.

\newpage
\section{Training Details}
We train every model in the main-paper tables on GR00T N1.7 and $\pi_{0.5}$, with the vision--language backbone frozen.
For a given benchmark and backbone, the conventional multi-view baseline (Conv.) and EE-VLA
share the same recipe; EE-VLA only adds the lightweight visual experts for the additional cameras.
\Cref{tab:app_train_models} lists the settings common to all benchmarks, \Cref{tab:app_train_data} the training data,
and \Cref{tab:app_train_recipes} the benchmark-specific schedules.

\par\medskip
{\centering
\footnotesize
\setlength{\tabcolsep}{4pt}
\renewcommand{\arraystretch}{1.1}
\begin{tabular*}{\textwidth}{@{\extracolsep{\fill}}lp{0.4\textwidth}p{0.4\textwidth}@{}}
  \toprule
  & GR00T N1.7 & $\pi_{0.5}$ \\
  \midrule
  Initialization & \raggedright GR00T N1.7 3B release & \raggedright $\pi_{0.5}$ base \tabularnewline
  Action chunk & \raggedright 8 steps (16 on ColosseumV2) & \raggedright 16 steps \tabularnewline
  Actions & \raggedright Arms and hands relative to the current state; percentile normalization & \raggedright Arms and hands relative to the current state; quantile normalization \tabularnewline
  Images & \raggedright $256 \times 256$ per camera & \raggedright $256 \times 256$ per camera \tabularnewline
  Augmentation & \raggedright Random crop (95\%), colour jitter & \raggedright Random crop (95\%), $\pm 5^\circ$ rotation, colour jitter \tabularnewline
  Optimizer & \raggedright AdamW, weight decay $10^{-5}$ & \raggedright AdamW ($\beta = (0.9, 0.95)$), weight decay $10^{-10}$ \tabularnewline
  Peak learning rate & \raggedright $1 \times 10^{-4}$ & \raggedright $5 \times 10^{-5}$ \tabularnewline
  Gradient clipping & \raggedright 1.0 & \raggedright 1.0 \tabularnewline
  Precision, parallelism & \raggedright bf16, DeepSpeed ZeRO-2 & \raggedright bf16 mixed precision, DDP \tabularnewline
  \midrule
  \multicolumn{3}{@{}l}{\textit{EE-VLA visual experts}} \\
  Visual expert & \raggedright One DINOv3 ViT-B/16 per additional camera, $256 \times 256$, fine-tuned & \raggedright Same \tabularnewline
  Representation & \raggedright One token per camera (\texttt{[CLS]} token, MLP and LayerNorm) & \raggedright Same \tabularnewline
  \bottomrule
\end{tabular*}
\captionof{table}{\textbf{Model and optimization settings} shared by all benchmarks. Bottom: the visual experts added by EE-VLA.}
\label{tab:app_train_models}
\par}
\medskip

{\centering
\footnotesize
\setlength{\tabcolsep}{4pt}

\begin{tabular*}{\textwidth}{@{\extracolsep{\fill}}l r r r@{}}
  \toprule
  Benchmark & Tasks & Episodes & Frames \\
  \midrule
  RoboCasa-GR1-Tabletop-Tasks & 24 & 24{,}000 & 5{,}820{,}277 \\
  ColosseumV2 & 10 & 988 & 154{,}199 \\
  OoS-Bench & 5 & 2{,}500 & 512{,}226 \\
  \bottomrule
\end{tabular*}

\captionof{table}{\textbf{Training data.} Frames at 20\,fps; tasks are sampled in proportion to their number of frames.}
\label{tab:app_train_data}
\par}
\medskip

{\centering
\footnotesize
\setlength{\tabcolsep}{4pt}
\begin{tabular*}{\textwidth}{@{\extracolsep{\fill}}l ccc@{}}
  \toprule
  & RoboCasa-GR1-Tabletop-Tasks & ColosseumV2 & OoS-Bench \\
  \midrule
  \multicolumn{4}{@{}l}{\textit{GR00T N1.7}} \\
  Initialization & GR00T N1.7 3B release & RoboCasa-GR1-Tabletop-Tasks$^\dagger$ & RoboCasa-GR1-Tabletop-Tasks$^\dagger$ \\
  Steps & 60k & 60k & 10k \\
  Global batch & 512 & 640 & 320 \\
  LR schedule & Cosine, 3k warmup & Cosine, 3k warmup & Cosine, 500 warmup \\
  Expert-token dropout & 0.2 & 0.2 & 0.0 \\
  GPUs & $16\times$ GB300 & $64\times$ H100 & $32\times$ H100 \\
  \midrule
  \multicolumn{4}{@{}l}{\textit{$\pi_{0.5}$}} \\
  Initialization & $\pi_{0.5}$ base & $\pi_{0.5}$ base & $\pi_{0.5}$ base \\
  Steps & 70k & 70k & 10k \\
  Global batch & 512 & 512 & 512 \\
  LR schedule & WSD & WSD & Cosine, 500 warmup \\
  Expert-token dropout & 0.2 & 0.0 & 0.2 \\
  GPUs & $64\times$ H100 & $64\times$ H100 & $64\times$ H100 \\
  \bottomrule
\end{tabular*}
\captionof{table}{\textbf{Benchmark-specific recipes.} Cosine: linear warmup, then cosine decay to 0. WSD: linear warmup over 10k steps, constant to 60k, cosine decay to 0 over the last 10k. $^\dagger$Initialized from our GR00T N1.7 RoboCasa-GR1-Tabletop-Tasks single-camera model (weights only).}
\label{tab:app_train_recipes}
\par}
\medskip

\paragraph{Robustness to Observation Loss.}
To evaluate robustness to observation loss, we introduce intermittent blackouts of the head-view camera during training and evaluation. All models in \Cref{tab:robocasa-gr1-blackout-success} follow the GR00T N1.7 training recipe for RoboCasa-GR1-Tabletop-Tasks. During training, head-view observations are masked in 2-s intervals (40 frames), with expected blackout rates of 10\%, 25\%, and 50\%. We select the best-performing blackout rate for each configuration. During evaluation, head-view observations are masked for 2 s with probability 0.25.

\section{Qualitative Analysis of Complementary Viewpoints}
\label{app:sec:qualitative}

\begin{figure*}[!t]
  \centering
  \begin{minipage}[t]{0.49\linewidth}
    \includegraphics[width=\linewidth]{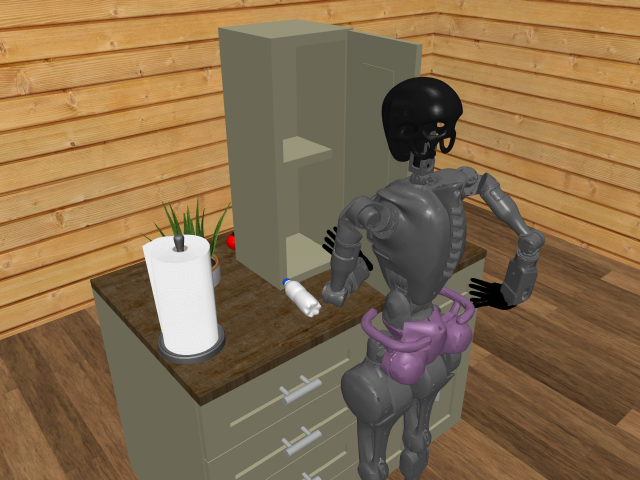}
  \end{minipage}\hfill
  \begin{minipage}[t]{0.49\linewidth}
    \includegraphics[width=\linewidth]{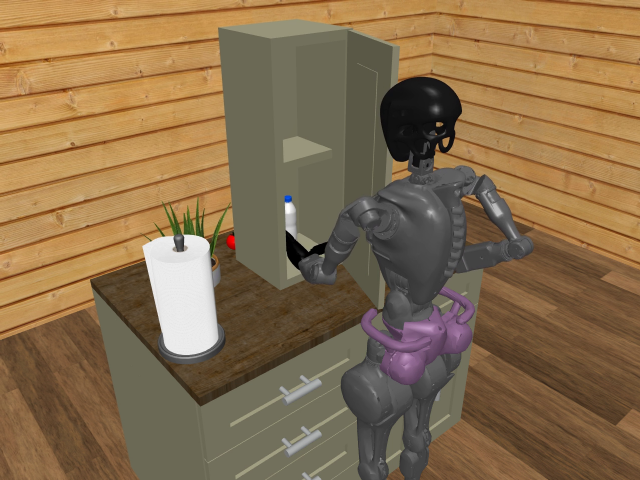}
  \end{minipage}
  \caption{\textbf{Object manipulation and multi-stage task execution on RoboCasa-GR1 (PnPBottleToCabinetClose).} \textbf{Left:} Conv.\ using only the head camera knocks the bottle over and fails to recover before the 720-step episode limit. In the displayed frame (step 250), the bottle lies on the countertop. \textbf{Right:} EE-VLA using the head camera and four edge cameras successfully places the bottle inside the cabinet (step 210) and subsequently closes the cabinet door, completing the task at step 264.}
  \label{fig:fs-robocasa}
\end{figure*}

\begin{figure*}[t]
  \centering
  \begin{minipage}[t]{0.49\linewidth}
    \includegraphics[width=\linewidth]{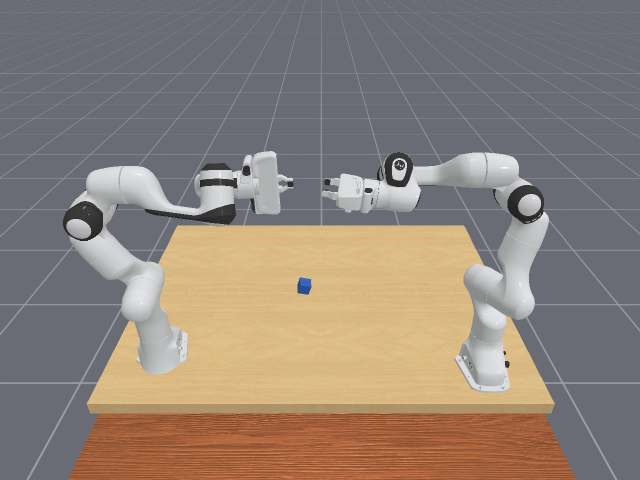}
  \end{minipage}\hfill
  \begin{minipage}[t]{0.49\linewidth}
    \includegraphics[width=\linewidth]{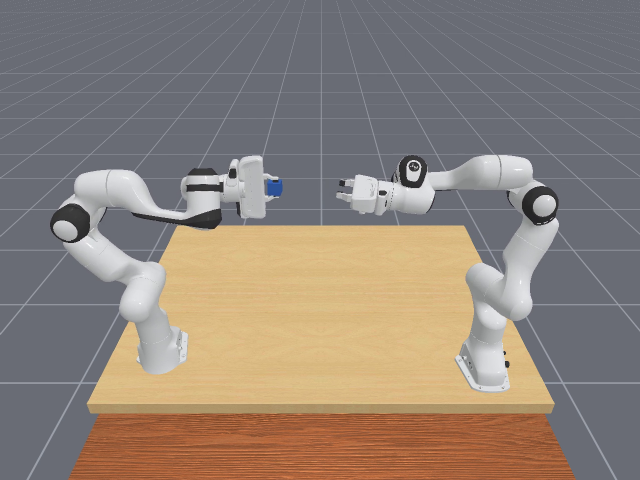}
  \end{minipage}
  \caption{\textbf{Bimanual coordination and object handover on ColosseumV2 (PickCube).} \textbf{Left:} Conv.\ using a single camera drops the cube during the bimanual handover and fails to complete the task within the 213-step episode limit. In the displayed frame (step 180), the cube is back on the table. \textbf{Right:} EE-VLA using one primary camera and three edge cameras successfully transfers the cube between the two arms, satisfying the task success criterion at step 137. To better visualize the completed handover, we continue the rollout for an additional 40 steps, after which the receiving arm holds the cube independently (step 177).}
  \label{fig:fs-colosseumv2}
\end{figure*}

\begin{figure*}[t]
  \centering
  \begin{minipage}[t]{0.49\linewidth}
    \includegraphics[width=\linewidth]{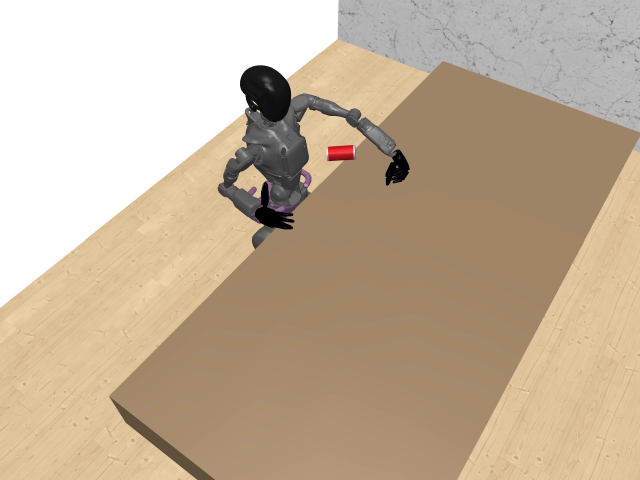}
  \end{minipage}\hfill
  \begin{minipage}[t]{0.49\linewidth}
    \includegraphics[width=\linewidth]{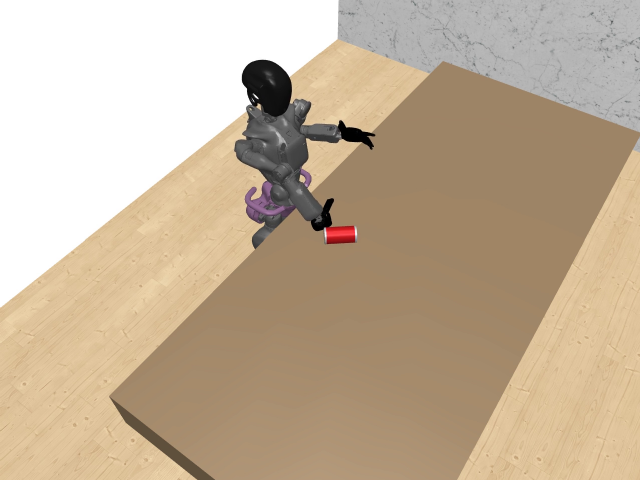}
  \end{minipage}
  \caption{\textbf{Interaction with dynamic objects on OoS-Bench (StopRollingCan).} \textbf{Left:} Conv.\ using only the head camera moves its hand away from the approaching can, allowing the can to roll past the robot and fall off the table (step 75). \textbf{Right:} EE-VLA using the head camera and four edge cameras successfully intercepts and stops the rolling can with its left hand, completing the task at step 64.}
  \label{fig:fs-oos}
\end{figure*}

\begin{figure*}[t]
  \centering
  \begin{minipage}[t]{0.49\linewidth}
    \includegraphics[width=\linewidth]{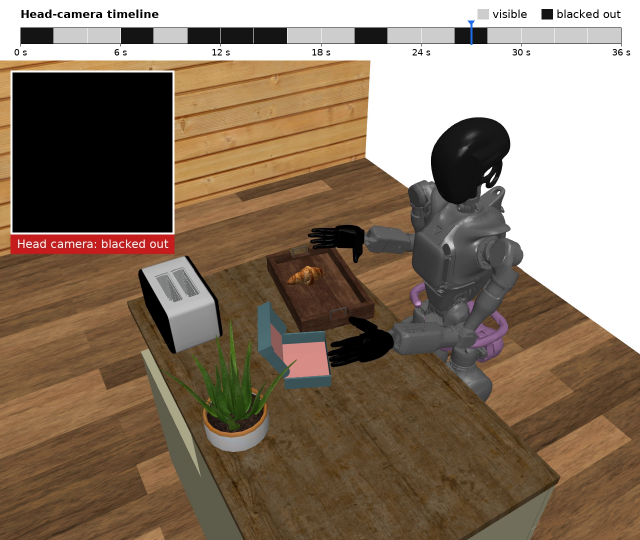}
  \end{minipage}\hfill
  \begin{minipage}[t]{0.49\linewidth}
    \includegraphics[width=\linewidth]{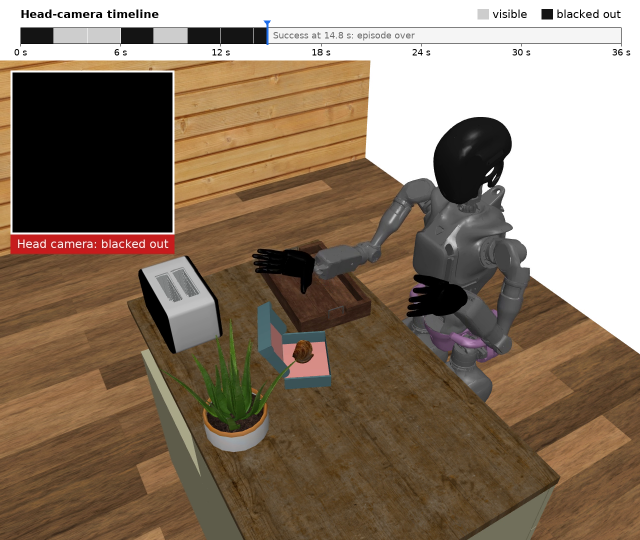}
  \end{minipage}
  \caption{\textbf{Robustness to primary observation loss on RoboCasa-GR1 (Novel: TrayToCardboardbox).} Following the head-camera blackout evaluation protocol (\Cref{tab:robocasa-gr1-blackout-success}), head-camera observations are intermittently blacked out in 2-second intervals. The inset in the upper-left corner of each image shows the head-camera observation received by the policy. \textbf{Left:} Conv.\ using only the head camera reaches toward the tray but fails to grasp the croissant within the 720-step episode limit. In the displayed frame (step 540), the head-camera observation is blacked out, and the croissant remains on the tray. \textbf{Right:} EE-VLA using the head camera and four edge cameras successfully places the croissant inside the box at step 296, despite the head-camera observations being blacked out during five of the eight 2-second intervals of the episode, including the final interval.}
  \label{fig:fs-blackout}
\end{figure*}

To better understand when complementary viewpoints can benefit manipulation, we qualitatively analyze the behavior of EE-VLA across diverse manipulation scenarios. Specifically, we examine the role of complementary viewpoints in object manipulation (\Cref{fig:fs-robocasa}), bimanual coordination (\Cref{fig:fs-colosseumv2}), interaction with dynamic objects (\Cref{fig:fs-oos}), and task execution under intermittent loss of primary visual observations (\Cref{fig:fs-blackout}).

Across the three benchmarks, we compare selected rollouts of GR00T N1.7 Conv.\ using a single camera and EE-VLA using additional edge cameras on the same tasks and scenes. To facilitate comparison of their manipulation behaviors and task execution, we provide visualizations recorded from an external third-person viewpoint that is not provided as input to either policy.

\Cref{fig:fs-robocasa,fig:fs-colosseumv2,fig:fs-oos} illustrate differences in manipulation behavior across diverse scenarios, while \Cref{fig:fs-blackout} illustrates the potential benefits of complementary viewpoints when the primary camera observations are intermittently unavailable. 

\end{document}